\documentclass[10pt,journal,compsoc]{IEEEtran}
\ifCLASSOPTIONcompsoc
  \usepackage[nocompress]{cite}
\else
  \usepackage{cite}
\fi
\usepackage{graphicx}
\usepackage{amsmath}
\usepackage{amssymb}
\usepackage{booktabs}
\usepackage{multirow}
\usepackage{url}
\usepackage[colorlinks=true,
            citecolor=blue,
            linkcolor=blue,
            urlcolor=blue]{hyperref}
\graphicspath{{figures/}}

\begin{document}

\title{AngleDrone: Benchmarking Full-Range Viewpoint Robustness in UAV Optical Object Detection}
\author{Xianping~Ma,~\IEEEmembership{Member,~IEEE,}
        Yukun~Li,
        Kunlin~Wu,
        Shan~Su,
        Chao~Peng,
        Xiaokang~Zhang,~\IEEEmembership{Senior Member,~IEEE,}
        Qing~Zhu,
        Yuanxin Ye,~\IEEEmembership{Member,~IEEE}
        \thanks{Xianping~Ma, Yukun~Li, Shan~Su, Chao~Peng, Qing~Zhu, and Yuanxin~Ye are with the Faculty of Geosciences and Engineering, Southwest Jiaotong University, Chengdu 611756, China. ({\em Corresponding author: Yuanxin~Ye})}
        \thanks{Kunlin~Wu is with the Society Hub, The Hong Kong University of Science and Technology (Guangzhou), Guangzhou 511453, China.} 
        \thanks{Xiaokang~Zhang is with the School of Artificial Intelligence, Wuhan University, Wuhan 430072, China.}
}

\markboth{AngleDrone Preprint}%
{AngleDrone: Benchmarking Full-Range Viewpoint Robustness in UAV Optical Object Detection}

\IEEEtitleabstractindextext{%
\begin{abstract}
Object detection in UAV optical imagery has become a key technology for intelligent perception and decision-making in real-world applications. However, existing aerial detection benchmarks provide limited viewpoint diversity, mainly covering restricted oblique or near-nadir views, leaving the impact of viewpoint variation on detection robustness insufficiently explored. To address this gap, we introduce \textbf{AngleDrone}, a viewpoint-resolved UAV traffic object detection benchmark covering the full pitch-angle range from $0^\circ$ to $90^\circ$. By integrating six publicly available UAV-related datasets acquired across diverse platforms, altitudes, and scenes, and harmonizing their annotations into a unified eight-class traffic-object taxonomy, AngleDrone contains 99,271 images with over 2.2 million annotated instances. All images are categorized into four viewpoint domains: grazing, low-oblique, high-oblique, and near-nadir, enabling systematic viewpoint-aware evaluation. We benchmark thirteen representative real-time detectors, including YOLO-series models and RT-DETR variants, under the AngleDrone evaluation protocol. Extensive experiments reveal pronounced category-specific variations in detection performance across viewpoints. To further interpret these variations from a geometric perspective, we introduce an object-relative metric, namely normalized projected silhouette area (NPSA), to characterize object observability across viewing angles and apply it to three representative traffic categories: cars, pedestrians, and cyclists. The NPSA profiles exhibit trends consistent with the corresponding detection patterns, providing a geometric basis for analyzing category-specific viewpoint sensitivity. More broadly, this work offers new insights into viewpoint robustness and paves the way for developing more reliable UAV object detectors across diverse viewing geometries.
\end{abstract}

}

\maketitle
\IEEEdisplaynontitleabstractindextext
\IEEEpeerreviewmaketitle

\IEEEraisesectionheading{\section{Introduction}\label{sec:intro}}
\IEEEPARstart{I}{ndustrial-grade} unmanned aerial vehicles (UAVs) are increasingly deployed in urban scenes, where optical aerial sensing supports intelligent traffic monitoring, emergency response, and governance planning~\cite{nex2014uav, colomina2014unmanned}. As UAV platforms become increasingly flexible in trajectory and altitude control, UAV-mounted cameras can capture objects from diverse viewing geometries, ranging from horizontal grazing observations ($0^\circ$) to vertical top-down views ($90^\circ$)~\cite{DOTA2017,du2018uavdt}. Such viewpoint variations introduce substantial changes in object appearance, including shape deformation, visible structure, scale, and contextual information, making viewpoint robustness a critical challenge for UAV object detection.

\begin{figure*}[t]
\centering
\includegraphics[width=\linewidth]{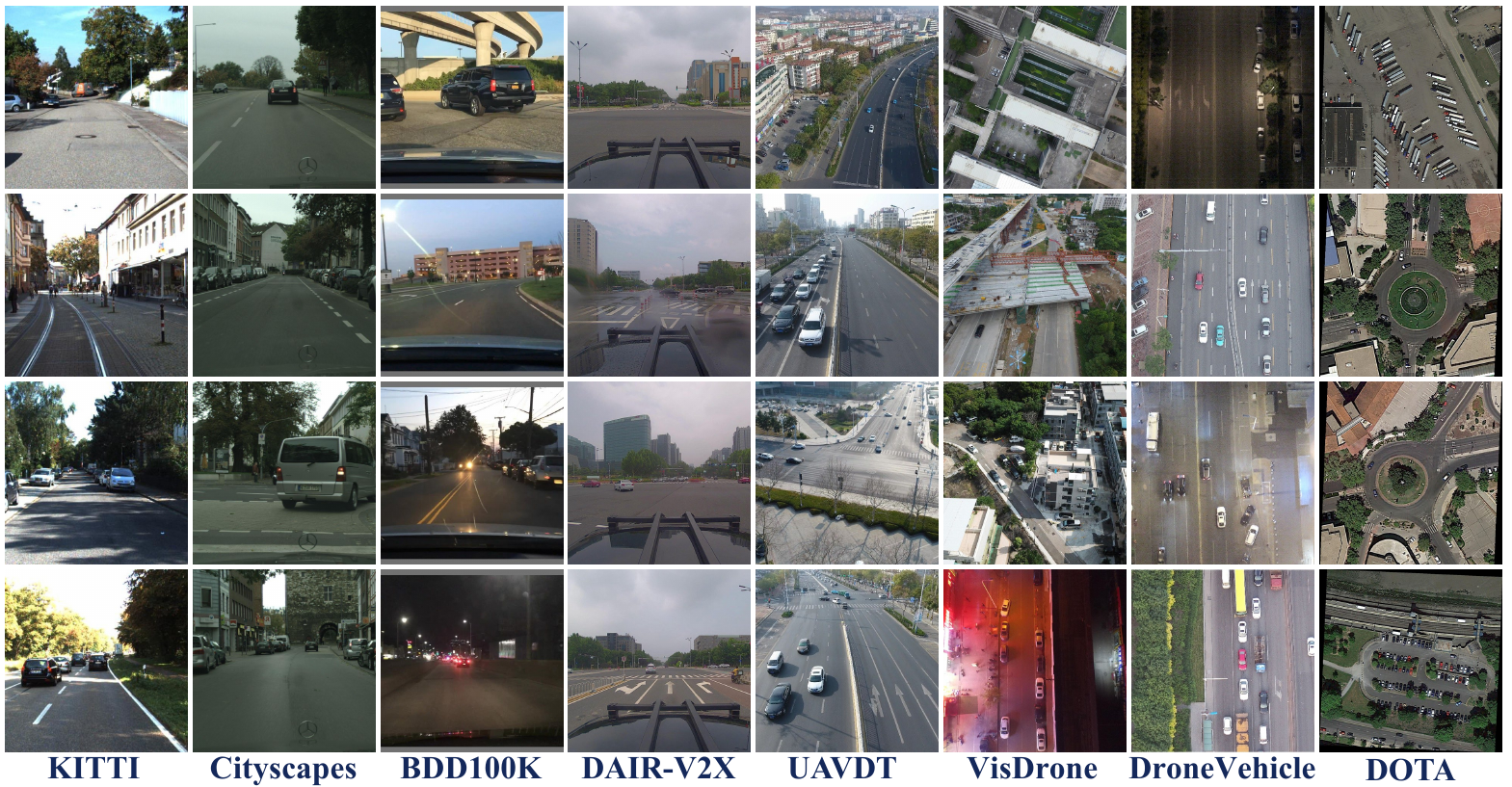}
\caption{Representative images from existing object detection datasets with different dominant viewpoints, including KITTI~\cite{geiger2012kitti}, Cityscapes~\cite{cordts2016cityscapes}, BDD100K~\cite{yu2020bdd100k}, DAIR-V2X~\cite{yu2022dairv2x}, UAVDT~\cite{du2018uavdt}, VisDrone~\cite{Zhu2021Detection}, DroneVehicle~\cite{sun2022dronevehicle}, and DOTA~\cite{DOTA2017}. These datasets exhibit highly concentrated viewpoint distributions, with limited coverage of intermediate oblique views, motivating the viewpoint diversity design of AngleDrone.}
\label{fig:compare_samples}
\end{figure*}
Existing object detection benchmarks, including ground-based traffic datasets and large-scale aerial datasets~\cite{geiger2012kitti, cordts2016cityscapes, yu2020bdd100k, du2019visdrone, li2020object, Zhu2021Detection, yu2022dairv2x, sun2022dronevehicle, cheng2023towards}, have substantially advanced the field by providing large-scale annotations, standardized evaluation protocols, and open-source resources. However, their viewpoint coverage remains uneven, as illustrated in Fig.~\ref{fig:compare_samples}. Current benchmarks predominantly occupy the two extremes of the viewpoint spectrum, leaving intermediate oblique views insufficiently represented. For example, DOTA~\cite{DOTA2017} mainly contains satellite and fixed-wing aerial imagery, whereas BDD100K~\cite{yu2020bdd100k} and KITTI~\cite{geiger2012kitti} focus on ground-based perspectives. Consequently, existing datasets provide limited coverage of diverse viewing geometries, and most lack explicit viewpoint annotations or viewpoint-aware evaluation protocols.

\begin{figure}[t]
\centering
\includegraphics[width=\linewidth]{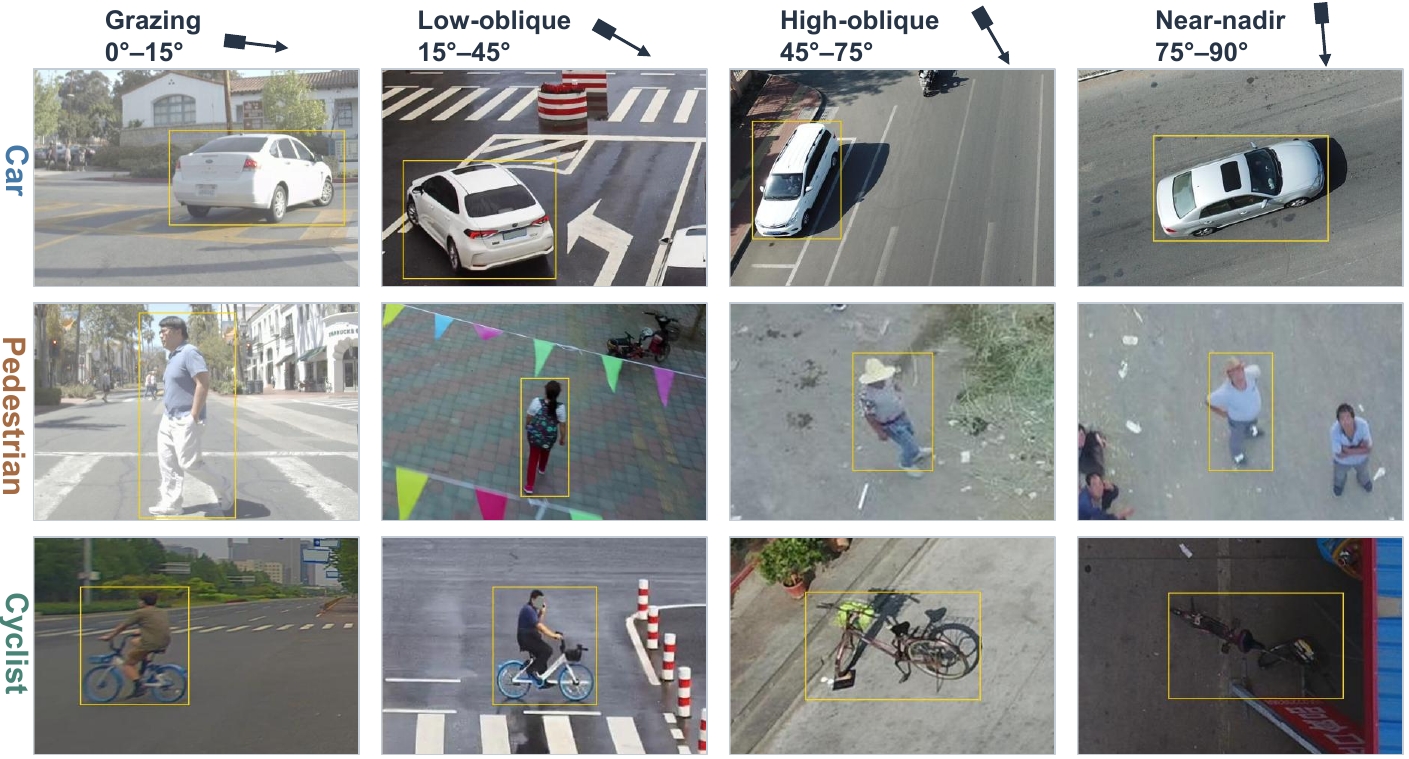}
\caption{Annotated representative examples from AngleDrone across the four viewpoint domains. Yellow boxes indicate annotated instances, and all crops are resized to the same display dimensions. As the pitch angle increases, visible structures shift from lateral features to upper surfaces, substantially changing the visual cues available for each category.}
\label{fig:real_views}
\end{figure}

Recent studies have increasingly explored cross-view object detection and viewpoint adaptation~\cite{ASCDet,MVFF}, reflecting growing interest in this emerging research direction. Nevertheless, explicit consideration of pitch-angle variations in detector design and systematic evaluation across the full range of UAV viewing geometries remain limited. In practical deployments, UAVs operate under dynamic trajectories, altitudes, and camera orientations, requiring detectors to maintain reliable performance across varying viewpoints rather than a fixed imaging configuration~\cite{leng2024recent}. Such viewpoint variations can substantially alter object appearances, as illustrated in Fig.~\ref{fig:real_views}. For example, vehicles captured from grazing views exhibit elongated shapes and rich side structures, whereas those observed from near-nadir views present compact appearances with more complete outlines. These characteristics highlight the need for systematic evaluation of detector performance across different pitch angles and further analysis of the geometric factors associated with category-dependent viewpoint sensitivity.

\begin{table*}[t]
\centering
\caption{Comparison between AngleDrone and representative aerial and UAV object detection datasets. Instance counts marked with $\approx$ are derived from category-wise statistics reported in the original papers. Qualitative viewpoint descriptions do not imply explicit pitch-angle annotations.}
\label{tab:compare_datasets}
\begin{tabular}{l c r r l l}
\hline
\textbf{Dataset} &\textbf{Year} &\textbf{Images} &\textbf{Instances} &\textbf{Viewpoint coverage} &\textbf{Viewpoint label} \\
\hline
DOTA~\cite{DOTA2017}& 2018 & 2,806 & 188,282 & Near-nadir & - \\
DIOR~\cite{li2020object}& 2020 & 23,463 & 192,472 & Near-nadir & - \\
VisDrone~\cite{Zhu2021Detection}& 2022 & 10,209 & $\approx$542k & Oblique to near-nadir & - \\
DroneVehicle~\cite{sun2022dronevehicle}& 2022 & 56,878 & 953,087 & Mainly top-down & - \\
SODA-A~\cite{cheng2023towards}& 2023 & 2,513 & 872,069 & Near-nadir & - \\
DFGOVD~\cite{zheng2026dfgovd}& 2026 & 33,669 & 816,239 & Near-nadir & - \\
UAVDT~\cite{du2018uavdt}& 2018 & 40,735 & $\approx$803k & Oblique to near-nadir & Coarse camera-view attribute \\
CODrone~\cite{ye2026codrone}& 2025 & 10,004 & 443,592 & $30^\circ$ and $90^\circ$ camera angles & 2 pitches, 3 altitudes \\
\hline
\textbf{AngleDrone (ours)}& - & \textbf{99,271} & \textbf{2,198,848}& \textbf{Full $0^\circ$-$90^\circ$}& \textbf{Per-image, 4 domains} \\
\hline
\end{tabular}
\end{table*}
To address these limitations, we develop \textbf{AngleDrone}, a viewpoint-resolved benchmark for UAV optical object detection. The benchmark integrates six public datasets under a unified traffic-object taxonomy and organizes images into four pitch-angle domains spanning $0^\circ$-$90^\circ$. This four-domain organization provides the basis for systematic viewpoint-specific evaluation. Accordingly, we establish a unified evaluation protocol and benchmark thirteen representative real-time detectors to examine their performance across different viewing geometries. Extensive experiments demonstrate that viewpoint variations substantially affect object detection performance, with distinct sensitivity patterns across object categories. We further analyze these patterns from the perspective of instance size and introduce the normalized projected silhouette area (NPSA) to provide a deeper geometric interpretation of viewpoint sensitivity. Building on previous studies of projected-area-based viewpoint assessment~\cite{dutagaci2010benchmark,secord2011perceptual}, NPSA normalizes the projected silhouette area at each viewpoint by the maximum projected area of the same object across sampled viewpoints, providing an object-relative measure of geometric observability. We examine three representative traffic categories: car, pedestrian, and cyclist, to demonstrate its analytical utility. Their distinct NPSA profiles are consistent with the corresponding detection patterns, providing a geometric basis for analyzing category-specific viewpoint sensitivity. The main contributions of this work are summarized as follows:
\begin{itemize}
\item We construct \textbf{AngleDrone}, a multi-source UAV optical detection benchmark comprising 99,271 images and over 2.2 million annotated instances across eight traffic-object categories and four viewpoint domains.
\item We establish a viewpoint-resolved evaluation protocol and benchmark thirteen representative real-time detectors, systematically revealing their performance variations across viewing geometries and object categories.
\item We introduce \textbf{NPSA}, an object-relative geometric metric for characterizing viewpoint-dependent silhouette observability and providing geometric insights into category-specific detection sensitivity.
\end{itemize}
The remainder of this paper is organized as follows. Section~\ref{sec:related} reviews related work on aerial object detection and viewpoint analysis. Section~\ref{sec:dataset} describes the construction of AngleDrone. Section~\ref{sec:properties} presents the statistical properties of AngleDrone. Section~\ref{sec:geometric_characterization} introduces NPSA and its geometric formulation. Section~\ref{sec:benchmarks} presents the benchmark settings, experimental results, and comprehensive analyses. Section~\ref{sec:conclusion} concludes the paper.

\section{Related Work}\label{sec:related}
\subsection{Aerial Detection Benchmarks}\label{sec:rw_benchmarks}
Large-scale aerial benchmarks have driven substantial progress in aerial object detection. DOTA~\cite{DOTA2017} and DIOR~\cite{li2020object} provide large-scale evaluation on satellite and aerial imagery, while SODA-A~\cite{cheng2023towards} focuses on small-object detection in high-resolution aerial scenes. These datasets predominantly feature top-down or near-nadir observations. Drone-captured benchmarks, including VisDrone~\cite{Zhu2021Detection}, UAVDT~\cite{du2018uavdt}, and DroneVehicle~\cite{sun2022dronevehicle}, extend detection to low-altitude UAV imagery and introduce more diverse viewing conditions. Nevertheless, their viewpoint distributions remain limited, particularly in grazing observations. UAVDT also provides three coarse camera-view attributes (front, side, and bird views), but these categorical labels do not support fine-grained pitch-angle analysis.

Recent benchmarks further advance UAV detection along specialized dimensions~\cite{ye2026codrone, zheng2026dfgovd, Iaboni_2026_CVPR, imad2026saad}. CODrone~\cite{ye2026codrone} introduces high-resolution oriented object detection with three flight altitudes and two camera-angle settings ($30^\circ$ and $90^\circ$), providing image-level acquisition annotations across six configurations. However, its angular sampling remains discrete. DFGOVD~\cite{zheng2026dfgovd} advances fine-grained oriented vehicle detection with 33,669 images, 816,239 instances, and 53 vehicle categories, emphasizing detailed category discrimination and oriented localization. Its focus is complementary to viewpoint-oriented evaluation, as it does not provide explicit pitch-angle annotations. Other resources, such as UAVDE-2M and UAVCAP-15K~\cite{weng2025cross}, extend UAV perception toward open-vocabulary detection and vision-language learning.

Table~\ref{tab:compare_datasets} compares AngleDrone with representative aerial and UAV detection benchmarks. Existing datasets have advanced data scale, image resolution, category diversity, and annotation granularity, with some also incorporating limited camera-view or acquisition-angle information. However, full-range $0^\circ$-$90^\circ$ pitch-angle coverage and per-image viewpoint-domain annotations remain unavailable in these benchmarks. AngleDrone complements existing resources by explicitly organizing data according to viewing geometry and enabling systematic evaluation across the full viewpoint spectrum.

\subsection{Viewpoint Robustness in Aerial Object Detection}
Existing methods have explored viewpoint-related variations primarily through domain-robust representation learning and domain adaptation~\cite{wu2019ndft,lee2021andft, ruan2026improving}. NDFT~\cite{wu2019ndft} and its subsequent extensions~\cite{lee2021andft} exploit UAV acquisition metadata to disentangle nuisance factors and learn domain-invariant representations. More recent studies further incorporate fine-grained imaging conditions, including camera pitch, into domain feature decomposition~\cite{jin2024domain}. Domain adaptation methods, such as HANet~\cite{ma2024hanet}, also improve detection generalization by aligning features across different aerial imaging conditions.

Recent research has further extended cross-view representation learning to aerial detection. Kini et al. investigate the transfer of visual-language representations from ground to aerial views~\cite{kini2025cross}, while UAV open-vocabulary detection methods explore image-text collaboration to improve recognition under aerial domain shifts~\cite{tao2025uav}. Despite these advances, viewpoint variations are predominantly addressed as part of broader domain shifts, with limited investigation of detection performance across the full pitch-angle spectrum. The category-dependent effects of viewpoint changes also remain insufficiently characterized, motivating systematic viewpoint-aware evaluation.

\begin{table*}[t]
\centering
\caption{Image sources of AngleDrone, with acquisition platform, image resolution, main scenes, and covered viewpoint domains. Instance counts include only images with publicly available annotations.}
\label{tab:image_sources}
\footnotesize
\setlength{\tabcolsep}{4pt}
\begin{tabular}{l p{3.2cm} l p{4.0cm} c r r}
\toprule
Subset & Platform / mounting & Resolution & Main scenes & Coverage & Images & Instances \\
\midrule
FLIR ADAS~\cite{flir2019adas}           & Vehicle front camera       & 640$\times$512     & Urban roads, highways                       & $0^\circ$-$15^\circ$  & 5,142  & 40,752  \\
CoopScenes~\cite{vosshans2025coopscenes}         & Vehicle front camera         & 1920$\times$1080-1200 & Urban roads                                    & $0^\circ$-$15^\circ$  & 1,770  & 12,097  \\
DroneVehicle~\cite{sun2022dronevehicle} & UAV                   & 840$\times$712        & Urban roads, residential areas & $75^\circ$-$90^\circ$ & 19,459 & 309,253 \\
DAIR-V2X-I~\cite{yu2022dairv2x}         & Roadside pole camera         & 1920$\times$1080      & Urban intersections                         & $15^\circ$-$45^\circ$ & 8,577  & 318,312 \\
DAIR-V2X-V~\cite{yu2022dairv2x}         & Vehicle front camera         & 1920$\times$1080      & Urban roads                                 & $0^\circ$-$15^\circ$  & 15,285 & 295,717 \\
VisDrone~\cite{Zhu2021Detection}        & UAV                          & Various               & Urban and suburban areas                      & $0^\circ$-$90^\circ$  & 8,629 & 458,894 \\
UAVDT~\cite{du2018uavdt}                & UAV                          & 1024$\times$540       & Urban roads, intersections       & $15^\circ$-$90^\circ$\,$^{\dagger}$ & 40,409 & 763,823 \\
\midrule
Total & & & & & 99,271 & 2,198,848 \\
\bottomrule
\end{tabular}
\end{table*}
\subsection{Viewpoint Estimation and Geometric View Analysis}
Inferring imaging geometry from visual content is a classical problem in computer vision. UAV attitude and camera pose can be obtained from onboard navigation systems or image metadata, but such information is often unavailable or inconsistent across public datasets. Vision-based pose estimation, including absolute pose regression~\cite{kendall2015posenet} and feature-matching-based relative pose estimation~\cite{sarlin2020superglue}, generally relies on known scenes or multi-view constraints, limiting its applicability to heterogeneous single-image collections. Single-image calibration methods estimate camera orientation from visual cues such as horizon lines and vanishing points~\cite{workman2016horizon,hold2018perceptual,jin2023perspective}. However, these methods become less reliable as the viewing direction approaches nadir, where horizon and vanishing-point cues are less informative. Consequently, existing approaches do not directly provide a consistent and scalable solution for viewpoint annotation across heterogeneous UAV imagery.

Geometric descriptors, particularly projected area and silhouette properties, have long been investigated in 3D viewpoint assessment~\cite{dutagaci2010benchmark,secord2011perceptual}. A broader survey summarizes various geometric and perceptual criteria for viewpoint selection~\cite{bonaventura2018survey}. Recent studies have further explored learning-based viewpoint quality prediction~\cite{hartwig2022learning} and projected-geometry analysis~\cite{lopez2025projected}. However, these studies primarily focus on viewpoint selection and quality assessment of 3D models, with limited attention to geometric observability under varying UAV viewing angles and its relationship with object detection performance.

\subsection{Evaluation Protocols and Toolkits for Detection}\label{sec:rw_toolkit}
Standardized evaluation protocols are essential for reproducible and comparable object detection benchmarks. PASCAL VOC~\cite{everingham2010pascal} and COCO~\cite{lin2014microsoft} establish widely adopted AP-based evaluation, with COCO further supporting multi-scale assessment. Subsequent protocols extend evaluation to category-frequency subsets, such as LVIS~\cite{gupta2019lvis} and TIDE~\cite{bolya2020tide}. Open-source toolkits, including MMDetection~\cite{chen2019mmdetection}, Detectron2~\cite{wu2019detectron2}, and Ultralytics~\cite{jocher2023yolov8}, further facilitate standardized model training and evaluation. For aerial detection, DOTA~\cite{DOTA2017} and VisDrone~\cite{Zhu2021Detection} provide dedicated evaluation tools and challenge protocols. Despite these advances, acquisition viewpoint has rarely been incorporated as an explicit evaluation dimension, leaving viewpoint-dependent detection performance insufficiently characterized.

\section{Construction of AngleDrone}\label{sec:dataset}
\subsection{Dataset Collection and Organization}\label{sec:collection}
UAVs offer flexible viewing geometries for ground-target observation, yet existing public datasets typically cover only a limited portion of the full viewpoint range. AngleDrone therefore adopts a multi-source integration strategy to achieve comprehensive viewpoint coverage. Seven publicly available data subsets are integrated, as summarized in Table~\ref{tab:image_sources}, comprising 99,271 images and 2,198,848 annotated object instances. These subsets encompass UAV-based, vehicle-mounted, and roadside observations with complementary imaging geometries. AngleDrone focuses exclusively on optical imagery, using only the RGB images from FLIR ADAS and DroneVehicle.

\begin{figure}[t]
\centering
\includegraphics[width=\linewidth]{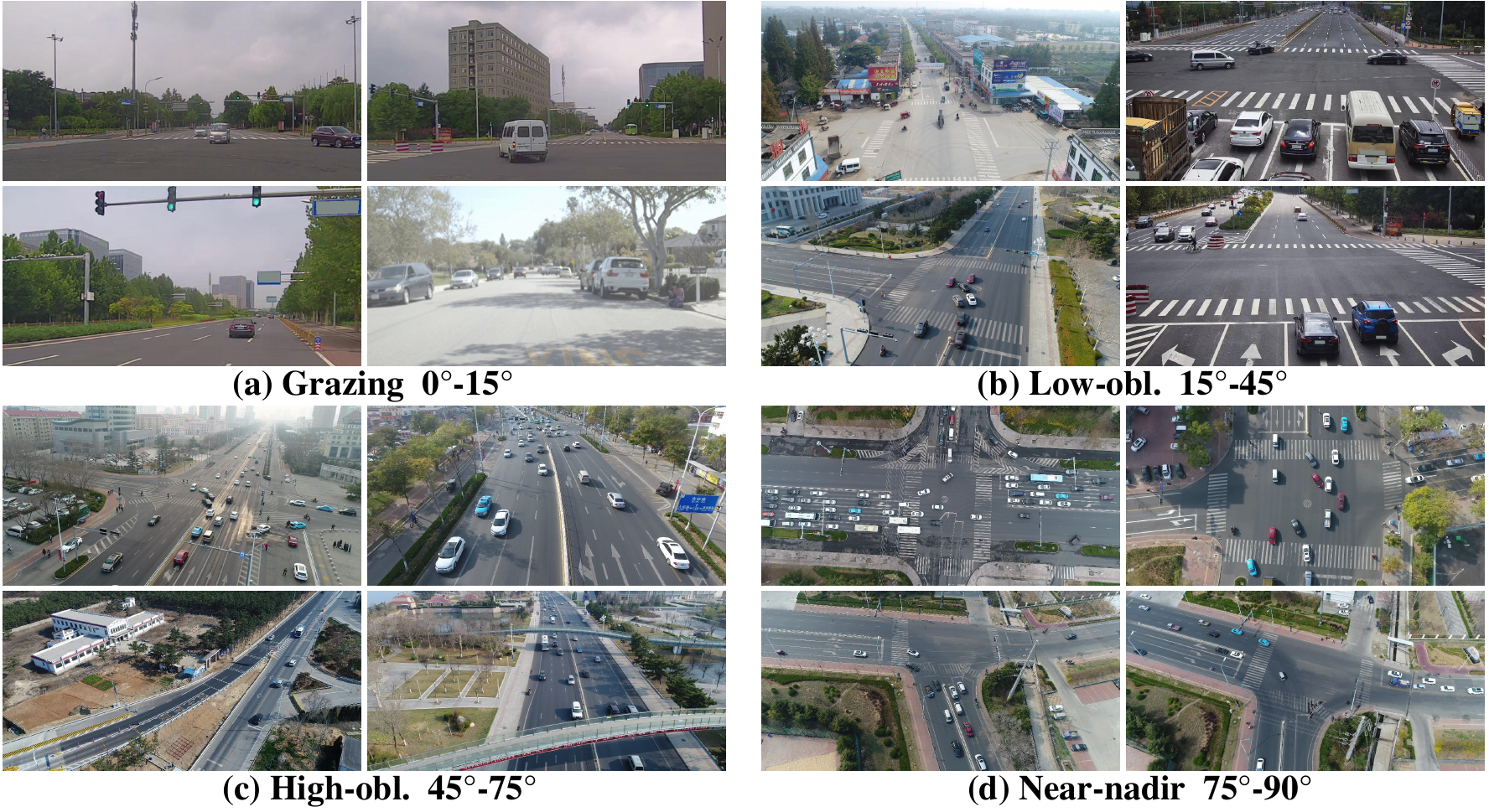}
\caption{Representative samples of AngleDrone across the four viewpoint domains. The appearance, scale, and layout of the same categories change substantially across viewpoint domains.}
\label{fig:samples}
\end{figure}
The selected data sources exhibit complementary viewpoint distributions. UAVDT and VisDrone primarily provide aerial observations ranging from low-oblique to near-nadir views. DroneVehicle provides near-nadir observations, whereas DAIR-V2X-I contributes low-oblique views captured by roadside cameras. FLIR ADAS, CoopScenes, and DAIR-V2X-V supplement the grazing domain with vehicle-mounted observations. These ground-level sources provide near-horizontal viewing geometries relevant to low-altitude UAV operations but rarely represented in existing aerial datasets.

\begin{figure}[t]
\centering
\includegraphics[width=\linewidth]{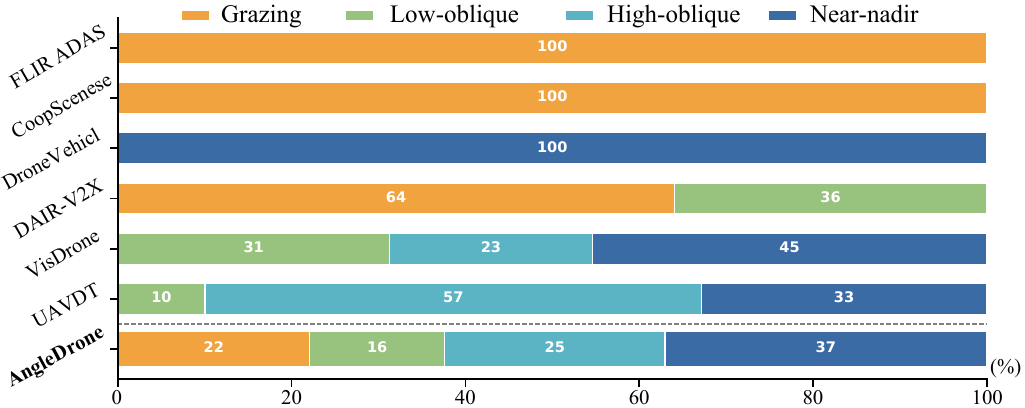}
\caption{Viewpoint coverage comparison between the source datasets and AngleDrone. Each row shows the proportion of images distributed across the four viewpoint domains.}
\label{fig:coverage}
\end{figure}

The integrated imagery is organized into four viewpoint domains according to camera pitch angle: grazing ($0^\circ$-$15^\circ$), low-oblique ($15^\circ$-$45^\circ$), high-oblique ($45^\circ$-$75^\circ$), and near-nadir ($75^\circ$-$90^\circ$). Fig.~\ref{fig:samples} presents representative samples from each domain, illustrating substantial variations in object appearance, scale, visible structure, and spatial layout. Fig.~\ref{fig:coverage} compares the viewpoint distributions of individual sources and demonstrates the comprehensive coverage achieved by AngleDrone. The resulting viewpoint domains differ in source composition, and the implications for benchmark evaluation are analyzed in Section~\ref{sec:cross_source}.

Source annotations are harmonized into a unified detection format with consistent category definitions and horizontal bounding boxes. Image-level metadata record the source subset, viewpoint label, and classification confidence. Images from video sequences are sampled at fixed intervals to reduce temporal redundancy. AngleDrone is divided into training, validation, and test sets at an approximate ratio of 5:2:3, comprising 49,599, 19,860, and 29,812 images, respectively. The three sets maintain comparable distributions of data sources, viewpoint domains, and object categories.

\subsection{Viewpoint Annotation and Verification}\label{sec:annotation}
\textbf{Viewpoint classifier.}
We employ DINOv3~\cite{simeoni2025dinov3} (ViT-L/16) as a frozen feature extractor for viewpoint classification. A lightweight classification head, consisting of LayerNorm, Dropout ($p=0.2$), and a linear projection layer, is trained on the concatenation of the [CLS] token and average-pooled patch embeddings.

The classifier is trained using 4,478 seed images with manually assigned viewpoint labels. Images from single-viewpoint sources are labeled according to their acquisition configurations. For multi-viewpoint sources, images with nearly identical viewpoints are first grouped into folders, and annotators visually assign each folder to a viewpoint domain. Seed images are then randomly sampled from each domain. The seed images are divided into training and test sets at an approximate ratio of 5:2. All input images are resized to $224\times224$, with random resized cropping (crop ratio of 0.8-1.0) applied during training. The classifier is trained for 8 epochs using AdamW with an initial learning rate of $3\times10^{-4}$, a weight decay of $5\times10^{-4}$, a cosine annealing schedule, and a batch size of 4. Class-weighted cross-entropy loss with label smoothing is employed to mitigate class imbalance.

\begin{figure}[t]
\centering
\includegraphics[width=0.8\columnwidth]{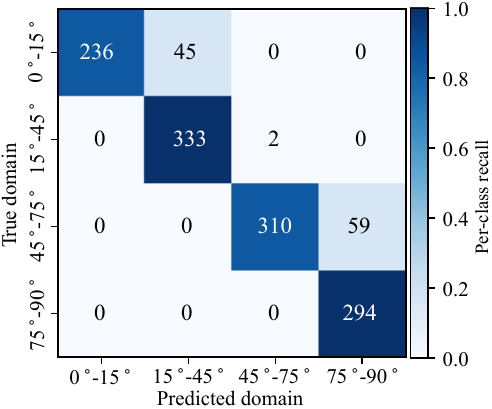}
\caption{Confusion matrix of the DINOv3-based viewpoint classifier on the test set. Cells are colored by row-normalized recall and annotated with image counts. All misclassifications occur between adjacent viewpoint domains.}
\label{fig:confusion}
\end{figure}

The viewpoint classifier achieves an accuracy of 91.71\% and a macro-averaged F1 of 91.66\% on the test set of 1,279 images. Fig.~\ref{fig:confusion} reveals a structured error distribution, with all misclassifications occurring between adjacent viewpoint domains. These errors consistently shift toward steeper viewing angles, indicating a directional bias in viewpoint prediction. Low-confidence predictions are primarily associated with challenging imaging conditions, including nighttime illumination, severe glare, and low-texture surfaces.

\textbf{Human verification.}
We further conduct human verification to assess the reliability of the initial viewpoint predictions. A total of 2,000 images are sampled across the four predicted viewpoint domains (500, 500, 500, and 500, respectively), with preferential sampling of low-confidence predictions. Specifically, 75.4\% of the sampled images have prediction confidence below 0.7. Each image is independently examined by three annotators, and the final verification result is determined by majority voting.

\begin{table}[t]
\centering
\small
\caption{Human verification accuracy of initial viewpoint predictions by source and prediction confidence. The sampled images are biased toward low-confidence predictions, with 75.4\% having confidence below 0.7.}
\label{tab:source_acc}
\begin{tabular}{lrrr}
\toprule
Group & Sampled & Correct & Accuracy \\
\midrule
\multicolumn{4}{l}{\textit{By source}} \\
\quad UAVDT        & 800 & 787 & 98.38\% \\
\quad DroneVehicle & 337 & 337 & 100.00\% \\
\quad VisDrone     & 240 & 208 & 86.67\% \\
\quad FLIR ADAS    & 623 & 493 & 79.13\% \\
\midrule
\multicolumn{4}{l}{\textit{By confidence}} \\
\quad $<0.7$   & 1{,}507 & 1{,}332 & 88.39\% \\
\quad $\ge0.7$ & 493     & 493     & 100.00\% \\
\midrule
Overall & 2{,}000 & 1{,}825 & 91.25\% \\
\bottomrule
\end{tabular}
\end{table}

Table~\ref{tab:source_acc} summarizes the verification results by data source and prediction confidence. The overall agreement between automatic predictions and human judgments reaches 91.25\%. Most misclassifications are concentrated in FLIR ADAS and VisDrone. In particular, incorrectly classified FLIR ADAS images account for 85.9\% (128/149) of the errors in the low-oblique domain. Excluding these images increases the verification accuracy of this domain from 70.2\% to 94.4\%, indicating that its relatively low agreement is largely attributable to source-specific misclassifications of ground-level imagery.

Prediction confidence is strongly associated with label reliability. All 493 sampled images with confidence $\geq 0.7$ are verified as correct, compared with 88.39\% of those below this threshold. These results demonstrate the utility of prediction confidence in identifying potentially incorrect viewpoint labels.

\textbf{Label refinement and reliability.}
All viewpoint labels identified as incorrect during human verification are manually corrected. Source-level refinement is additionally performed for FLIR ADAS, DAIR-V2X-V, and DroneVehicle according to their acquisition geometries, with their viewpoint labels fixed and confidence values set to 1.0 in the released manifest. All sampled images from FLIR ADAS and DroneVehicle agree with human judgments after source-level refinement. DAIR-V2X-I and CoopScenes are also assigned fixed viewpoint labels according to their camera mounting configurations. The remaining uncertainty associated with automatic viewpoint classification is therefore concentrated in UAVDT and VisDrone, both of which span multiple viewpoint domains.

The human verification accuracy of 91.25\% does not directly represent the overall label accuracy of AngleDrone, as 75.4\% of the verification samples have prediction confidence below 0.7. Following the principle of stratified sampling estimation, we estimate the potential label error by stratifying images according to data source and prediction confidence, with three confidence intervals: $[0,0.5)$, $[0.5,0.7)$, and $[0.7,1]$. The estimated error rate is formulated as

\begin{equation}
\widehat{R}_{\mathrm{err}} =
\frac{1}{N}
\sum_{s\in\mathcal{S}}
\sum_{b\in\mathcal{B}}
N_{s,b}
\left(1-\widehat{a}_{s,b}\right),
\label{eq:label_error}
\end{equation}

where $N$ denotes the total number of images in AngleDrone, $\mathcal{S}$ represents the multi-viewpoint sources (UAVDT and VisDrone), and $\mathcal{B}$ denotes the three confidence intervals. $N_{s,b}$ is the number of images in the corresponding stratum, and $\widehat{a}_{s,b}$ is the accuracy estimated from human verification within that stratum.

The preliminary stratified estimation yields approximately 532 potentially mislabeled images in UAVDT (1.32\%) and 1,299 in VisDrone (15.05\%), amounting to 1,831 images and an estimated overall error rate of 1.84\%. VisDrone accounts for 70.95\% of the estimated errors, consistent with its relatively low prediction confidence. In particular, VisDrone images with confidence below 0.5 achieve a verification accuracy of only 81.41\%. These results reveal substantial differences in viewpoint label reliability across data sources and identify low-confidence predictions as the primary source of potential annotation errors.

\subsection{Category Taxonomy and Label Harmonization}\label{sec:taxonomy}
The source datasets exhibit substantial discrepancies in category definitions, semantic granularity, and naming conventions, hindering direct annotation integration. For example, VisDrone distinguishes \texttt{pedestrian} from \texttt{people} and \texttt{tricycle} from \texttt{awning-tricycle}, whereas UAVDT adopts coarser vehicle categories, including \texttt{car}, \texttt{truck}, and \texttt{bus}. Semantically related categories may also differ in naming conventions, such as \texttt{person} and \texttt{Pedestrian}, or \texttt{motor} and \texttt{Motorcyclist}. Moreover, some datasets contain source-specific categories that extend beyond the primary traffic objects considered in AngleDrone.

AngleDrone establishes a unified taxonomy of eight traffic-related categories: \texttt{pedestrian}, \texttt{cyclist}, \texttt{motor}, \texttt{car}, \texttt{van}, \texttt{truck}, \texttt{bus}, and \texttt{misc}. Category harmonization follows three principles: \emph{semantic alignment}, \emph{granularity consolidation}, and \emph{controlled fallback}. Semantic alignment unifies differently named categories with equivalent meanings. Granularity consolidation merges related fine-grained categories into a common category, such as mapping \texttt{bicycle}, \texttt{tricycle}, and \texttt{awning-tricycle} to \texttt{cyclist}. Controlled fallback assigns infrequent but traffic-relevant categories to \texttt{misc}, with ambiguous, invalid, or explicitly ignored annotations excluded from evaluation.

All retained annotations are converted into a unified bounding-box format with consistent coordinate conventions and category identifiers. The resulting category distribution exhibits a pronounced long-tailed pattern, with \texttt{car} substantially outnumbering the remaining categories. This imbalance reflects the underlying category distributions of the source datasets and provides a challenging setting for evaluating category-level detection robustness across viewpoints.

\section{Properties of AngleDrone}\label{sec:properties}
AngleDrone contains 99,271 images with 2,198,848 annotated traffic-object instances. This section characterizes the benchmark in terms of viewpoint distribution, category distribution, instance size distribution, instance density, and source composition. These statistics provide an overview of the dataset composition and reveal several challenges associated with its broad $0^\circ$-$90^\circ$ pitch-angle coverage.

\subsection{Viewpoint Distribution}
\begin{figure}[t]
\centering
\includegraphics[width=\linewidth]{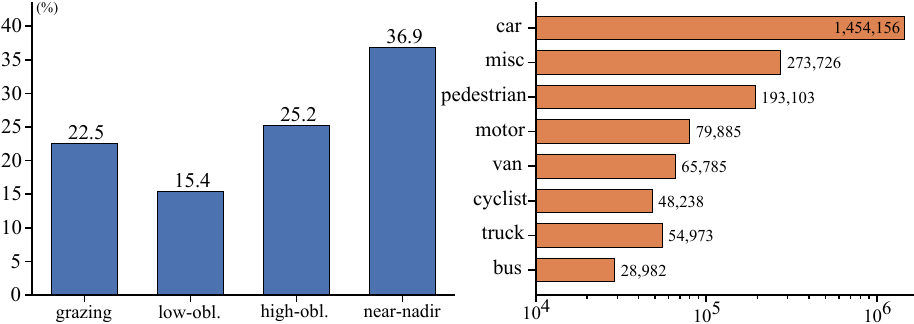}
\caption{Distribution of images across the four viewpoint domains (left) and the long-tailed instance distribution over the eight object categories on a logarithmic scale (right).}
\label{fig:dist}
\end{figure}

AngleDrone exhibits a broad viewpoint distribution across the four predefined pitch-angle domains, as shown in the left panel of Fig.~\ref{fig:dist}. The grazing domain contains 22,337 images (22.5\%), the low-oblique domain 15,311 images (15.4\%), the high-oblique domain 25,040 images (25.2\%), and the near-nadir domain 36,583 images (36.9\%). Although near-nadir views constitute the largest proportion, all four viewpoint domains are substantially represented, providing a solid basis for viewpoint-specific detection evaluation.

Table~\ref{tab:viewpoint_dist} reports the distribution for each subset. The training, validation, and test subsets preserve comparable viewpoint proportions, with the share of each domain varying by less than 1\% across subsets. Although the four domains are not perfectly balanced, even the least represented low-oblique domain contains more than 15,000 annotated images, including 4,666 test images, which provides sufficient data for domain-wise evaluation across the full viewpoint spectrum.

\begin{table}[t]
\centering
\caption{Viewpoint-domain distribution of the annotated images in AngleDrone for each subset, and per-domain category composition of all annotated instances. (\%)}
\label{tab:viewpoint_dist}
\footnotesize
\setlength{\tabcolsep}{4pt}
\begin{tabular}{lrrrr}
\toprule
Statistic & 0$^\circ$-15$^\circ$ & 15$^\circ$-45$^\circ$ & 45$^\circ$-75$^\circ$ & 75$^\circ$-90$^\circ$ \\
\midrule
\multicolumn{5}{l}{\textit{Images (ratio, \%)}} \\
Train & 11,201 (22.6) & 7,507 (15.1)  & 12,540 (25.3) & 18,351 (37.0) \\
Val   & 4,417 (22.2)  & 3,138 (15.8)  & 5,114 (25.8)  & 7,191 (36.2)  \\
Test  & 6,719 (22.5)  & 4,666 (15.7)  & 7,386 (24.8)  & 11,041 (37.0) \\
All   & 22,337 (22.5) & 15,311 (15.4) & 25,040 (25.2) & 36,583 (36.9) \\
\midrule
\multicolumn{5}{l}{\textit{Category composition (\%)}} \\
pedestrian & 8.4  & 15.0 & 6.1  & 6.1  \\
cyclist    & 4.4  & 3.9  & 1.1  & 0.7  \\
motor      & 5.5  & 6.7  & 1.6  & 1.9  \\
car        & 42.1 & 39.5 & 87.9 & 82.1 \\
van        & 4.0  & 3.7  & 1.7  & 2.9  \\
truck      & 2.7  & 1.5  & 1.1  & 4.1  \\
bus        & 1.6  & 0.9  & 0.4  & 2.1  \\
misc       & 31.3 & 28.8 & 0.1  & 0.1  \\
\bottomrule
\end{tabular}
\end{table}

\subsection{Category Distribution}
The eight object categories in AngleDrone exhibit a pronounced long-tailed distribution, as shown in the right panel of Fig.~\ref{fig:dist}. The \texttt{car} category dominates the benchmark with 1,454,156 instances, accounting for 66.13\% of all annotations, whereas \texttt{bus} comprises only 28,982 instances (1.32\%). This approximately 50-fold disparity highlights the substantial imbalance in category representation.

Category composition further varies across viewpoint domains, as reported in the lower part of Table~\ref{tab:viewpoint_dist}. The grazing and low-oblique domains contain relatively high proportions of pedestrians and miscellaneous objects. Specifically, \texttt{misc} accounts for 31.3\% and 28.8\% of the instances in these two domains, respectively, and the proportion of \texttt{pedestrian} reaches 15.0\% in the low-oblique domain. In contrast, \texttt{car} dominates the high-oblique and near-nadir domains, accounting for 87.9\% and 82.1\% of their instances, respectively. Few miscellaneous objects are annotated in these two domains, primarily because \texttt{misc} annotations originate almost exclusively from DAIR-V2X. Their scarcity thus reflects differences in annotation coverage rather than actual object prevalence. Such variations in category composition across viewpoint domains introduce an additional challenge for assessing viewpoint robustness in object detection.

\subsection{Instance Size Distribution}\label{sec:input_scale}
AngleDrone integrates images with substantially different native resolutions, as summarized in Table~\ref{tab:image_sources}. Before being fed into detectors, all images are resized while preserving their aspect ratios and padded to a standardized input size of $640\times640$ pixels. Consequently, object sizes in the original images do not necessarily reflect those observed by detectors. All instance size statistics are therefore computed in the 640-pixel input resolution. We characterize instance size using the square root of the bounding-box area, termed the effective side length, and follow the COCO convention~\cite{lin2014microsoft} to categorize objects as small ($<32$ pixels), medium ($32$-$96$ pixels), and large ($>96$ pixels). Across the 2,198,848 instances, the median effective side length is 16.2 pixels, with small, medium, and large objects accounting for 82.78\%, 16.44\%, and 0.78\%, respectively. Small objects thus constitute the overwhelming majority of AngleDrone.

Instance size varies considerably across viewpoint domains,  as shown in Table~\ref{tab:class_scale}. The median effective side lengths are 9.7, 11.4, 13.9, and 24.2 pixels across the four domains, increasing monotonically with pitch angle. The corresponding proportions of small objects are 88.23\%, 85.22\%, 93.46\%, and 71.17\%, with the highest proportion in the high-oblique domain and the lowest in the near-nadir domain. The standard deviations of the log effective side length are 0.417, 0.378, 0.257, and 0.270, respectively, indicating greater scale dispersion at lower pitch angles. Near-horizontal and oblique observations often capture objects at substantially different distances within the same image, whereas near-nadir observations generally exhibit more uniform imaging distances over relatively flat terrain. These results reveal substantial variations in both typical instance size and scale dispersion across viewpoint domains.

\begin{table}[t]
\centering
\caption{Median effective side length (in pixels) of each object category across the four viewpoint domains in the 640-pixel detector input resolution.}
\label{tab:class_scale}
\footnotesize
\setlength{\tabcolsep}{6pt}
\begin{tabular}{lcccc}
\toprule
Class & $0^\circ$-$15^\circ$ & $15^\circ$-$45^\circ$ & $45^\circ$-$75^\circ$ & $75^\circ$-$90^\circ$ \\
\midrule
pedestrian & 15.1 & 8.8 & 7.1 & 6.3 \\
cyclist    & 12.4 & 13.2 & 11.0 & 12.9 \\
motor      & 9.8  & 13.4 & 8.4  & 9.8 \\
car        & 14.7 & 20.5 & 14.5 & 24.9 \\
van        & 14.3 & 21.6 & 13.3 & 24.1 \\
truck      & 18.2 & 24.7 & 17.4 & 45.3 \\
bus        & 19.7 & 33.2 & 17.8 & 55.9 \\
misc       & 3.9  & 5.2  & 16.1 & 16.6 \\
\midrule
All        & 9.7  & 11.4 & 13.9 & 24.2 \\
\bottomrule
\end{tabular}
\end{table}
Category-specific statistics reveal distinct patterns of scale variation across viewpoints. Pedestrians exhibit a strictly decreasing median effective side length, from 15.1 pixels in the grazing domain to 6.3 pixels in the near-nadir domain, consistent with the reduced projection of their vertically elongated structures at steeper viewing angles. Vehicle categories generally exhibit non-monotonic variations. For example, the median effective side lengths of \texttt{car} are 14.7, 20.5, 14.5, and 24.9 pixels across the four domains, while \texttt{truck} and \texttt{bus} reach 45.3 and 55.9 pixels near nadir, respectively. These category-specific scale patterns provide statistical insights into the viewpoint-dependent detection performance.

To further quantify the factors associated with instance size, single-factor variance analyses show that object category, data source, and viewpoint domain individually explain 36.7\%, 28.2\%, and 14.1\% of the variance in log effective side length, respectively. These results highlight the strong association between instance size and object category. Overall, the pronounced small-object dominance and category-specific scale variations provide an important statistical basis for analyzing viewpoint-dependent detection performance.

\subsection{Instance Density}
AngleDrone encompasses highly crowded traffic scenes, with an average of 22.15 object instances per image and a maximum of 902 instances in a single image. Such scenes pose considerable challenges to object detection due to frequent object overlap, limited inter-object separation, and substantial scale variations. High instance density thus introduces an additional challenge to detection beyond variations in viewpoint and category composition.

\begin{table*}[t]
\centering
\caption{Distribution of images and instances across data sources and viewpoint domains in AngleDrone. Each cell reports the number of images / instances, and ``-'' indicates the absence of samples.}
\label{tab:source_domain}
\footnotesize
\setlength{\tabcolsep}{5pt}
\begin{tabular}{lccccc}
\toprule
Source & $0^\circ$-$15^\circ$ & $15^\circ$-$45^\circ$ & $45^\circ$-$75^\circ$ & $75^\circ$-$90^\circ$ & Total \\
\midrule
DAIR-V2X-V   & 15,285 / 295,717 & -               & -                & -                & 15,285 / 295,717 \\
CoopScenes   & 1,770 / 12,097   & -               & -                & -                & 1,770 / 12,097   \\
FLIR ADAS    & 5,142 / 40,752   & -               & -                & -                & 5,142 / 40,752   \\
DAIR-V2X-I   & -               & 8,577 / 318,312  & -                & -                & 8,577 / 318,312  \\
UAVDT        & 2 / 18           & 4,086 / 62,609   & 22,959 / 407,088  & 13,362 / 294,108  & 40,409 / 763,823 \\
VisDrone     & 138 / 4,779      & 2,648 / 181,178  & 2,081 / 114,035   & 3,762 / 158,902   & 8,629 / 458,894  \\
DroneVehicle & -               & -                & -                & 19,459 / 309,253  & 19,459 / 309,253 \\
\midrule
Total        & 22,337 / 353,363 & 15,311 / 562,099 & 25,040 / 521,123  & 36,583 / 762,263  & 99,271 / 2,198,848 \\
\bottomrule
\end{tabular}
\end{table*}
\subsection{Image Source Statistics}\label{sec:cross_source}
The viewpoint domains of AngleDrone exhibit distinct source compositions. Table~\ref{tab:source_domain} summarizes the numbers of images and instances contributed by each of the seven sources across the four viewpoint domains. Five sources are confined to a single viewpoint domain, whereas UAVDT and VisDrone primarily span the three domains from low-oblique to near-nadir. This complementary distribution underlies the comprehensive viewpoint coverage of AngleDrone.

The grazing domain predominantly comprises vehicle-mounted observations, with DAIR-V2X-V contributing 83.7\% of its instances. The low-oblique domain combines roadside and UAV observations, with DAIR-V2X-I and VisDrone accounting for 56.6\% and 32.2\%, respectively. The high-oblique and near-nadir domains consist entirely of UAV imagery. UAVDT dominates the high-oblique domain (78.1\%), whereas the near-nadir domain exhibits a more diverse source composition, with DroneVehicle, UAVDT, and VisDrone contributing 40.6\%, 38.6\%, and 20.8\%, respectively.

These statistics reveal an inherent association between viewpoint domain and acquisition conditions, including imaging platform, sensor characteristics, and image resolution. Viewpoint-specific detection performance therefore reflects not only variations in viewing geometry but also differences in source and scene composition. Each viewpoint domain in AngleDrone represents a realistic combination of imaging conditions rather than an isolated pitch-angle setting. Despite the heterogeneous origins of these observations, their complementary viewing geometries collectively reflect the diverse observation conditions anticipated in future UAV applications, where reliable object detection across the full viewpoint range will become increasingly important.

\begin{figure*}[t]
\centering
\includegraphics[width=\linewidth]{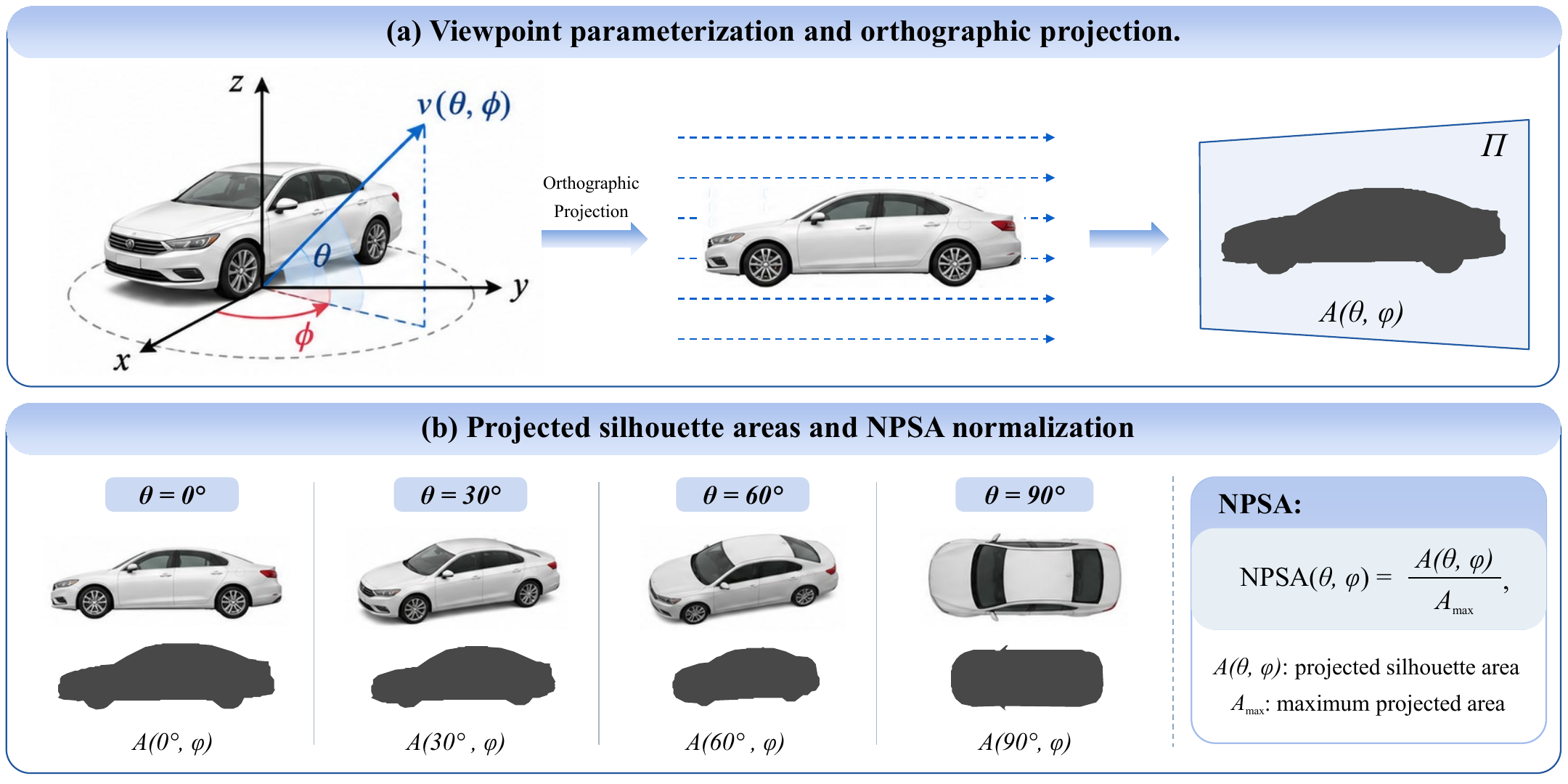}
\caption{Illustration of the proposed NPSA formulation: (a) viewpoint parameterization and orthographic projection; (b) normalization of projected silhouette areas across viewing directions.}
\label{fig:npsa_principle}
\end{figure*}
\section{Geometric Characterization of Viewpoint Sensitivity}\label{sec:geometric_characterization}
\subsection{Geometric Motivation}
Viewpoint variations fundamentally alter the two-dimensional appearance of three-dimensional objects. The same object observed from different directions may exhibit substantially different projected shapes, contours, and structural configurations. Such geometric variations are particularly pronounced in UAV imagery, where observation directions can range from nearly horizontal to vertically downward. Moreover, objects belonging to different categories exhibit distinct three-dimensional structures, resulting in heterogeneous geometric responses to viewpoint variations.

Conventional image-level measures, such as bounding-box area and effective side length, characterize the apparent spatial extent of objects under specific imaging conditions. However, these measures are jointly influenced by object dimensions, imaging distance, camera parameters, and image resolution. They do not explicitly characterize the geometric variation induced by changes in viewing direction.

Projected area and silhouette properties have been investigated in three-dimensional viewpoint assessment and selection~\cite{dutagaci2010benchmark,secord2011perceptual,bonaventura2018survey}. Inspired by these geometric perspectives, we introduce the normalized projected silhouette area (NPSA), a dimensionless measure that characterizes the relative variation in object silhouette area across viewing directions. NPSA establishes an object-centric geometric perspective for investigating category-dependent viewpoint sensitivity without relying on specific imaging configurations or detector architectures.

\subsection{Normalized Projected Silhouette Area}\label{sec:npsa_definition}
Let $\mathcal{M}_c$ denote a representative three-dimensional object model of category $c$ in an object-centered coordinate system, where the vertical axis is aligned with the upright direction of the object. As illustrated in Fig.~\ref{fig:npsa_principle}(a), a viewing direction is parameterized by the pitch angle $\theta$ and azimuth angle $\phi$, with the corresponding unit direction vector defined as

\begin{equation}
\mathbf{v}(\theta,\phi)=\begin{bmatrix}\cos\theta\cos\phi\\\cos\theta\sin\phi\\\sin\theta\end{bmatrix},
\label{eq:view_direction}
\end{equation}

where $\theta\in[0^\circ,90^\circ]$ represents viewing directions ranging from horizontal to nadir, and $\phi\in[0^\circ,360^\circ)$ describes the relative azimuthal orientation.

The object is orthographically projected onto a plane perpendicular to $\mathbf{v}(\theta,\phi)$. The projected silhouette area is formulated as

\begin{equation}
A_c(\theta,\phi)=\operatorname{Area}\left(\Pi_{\mathbf{v}(\theta,\phi)}(\mathcal{M}_c)\right),
\label{eq:projected_area}
\end{equation}

where $\Pi_{\mathbf{v}(\theta,\phi)}$ denotes orthographic projection along the viewing direction. The projected silhouette represents the union of the projected object regions, with overlapping regions counted only once.

Although UAV cameras acquire imagery through perspective projection, we adopt orthographic projection to characterize object projection geometry independently of distance-dependent perspective effects. This formulation is also supported by the weak-perspective approximation~\cite{szeliski2022computer}, under which perspective projection can be approximated by orthographic projection followed by uniform scaling when the depth variation within an object is small relative to its distance from the camera. Accordingly, the perspective-projected silhouette area satisfies

\begin{equation}
A_c^{\mathrm{persp}}(\theta,\phi)\approx\left(\frac{f}{Z_0}\right)^2 A_c(\theta,\phi),
\label{eq:weak_perspective}
\end{equation}

where $f$ denotes the focal length and $Z_0$ denotes the reference depth of the object in the camera coordinate system. The adopted orthographic formulation thus provides a controlled geometric characterization of viewpoint-induced silhouette variations without requiring specific camera configurations.

As illustrated in Fig.~\ref{fig:npsa_principle}(b), we define NPSA as the ratio between the projected silhouette area under a given viewing direction and the maximum projected silhouette area of the same object across the sampled viewing directions:

\begin{equation}
\operatorname{NPSA}_c(\theta,\phi)=\frac{A_c(\theta,\phi)}{\displaystyle\max_{\theta'\in\Theta,\,\phi'\in\Phi}A_c(\theta',\phi')},
\label{eq:npsa}
\end{equation}

where $\Theta$ and $\Phi$ denote the sampled pitch and azimuth angle sets, respectively. This object-specific normalization yields NPSA values within $[0,1]$ over the sampled viewing directions. Under weak-perspective conditions, the scale factor $(f/Z_0)^2$ also cancels out in the normalization when the imaging scale remains constant across viewing directions.

NPSA is invariant to uniform object scaling. Given a scaling factor $s>0$, the projected silhouette area satisfies

\begin{equation}
A_{s\mathcal{M}_c}(\theta,\phi)=s^2 A_{\mathcal{M}_c}(\theta,\phi),
\end{equation}

and consequently,

\begin{equation}
\operatorname{NPSA}_{s\mathcal{M}_c}(\theta,\phi)=\operatorname{NPSA}_{\mathcal{M}_c}(\theta,\phi).
\label{eq:npsa_invariance}
\end{equation}

NPSA therefore characterizes relative variations in projected silhouette area independently of uniform object scaling and specific imaging distances. Higher NPSA values indicate viewing directions presenting relatively larger projected silhouettes of the same object, whereas lower values indicate greater reductions in projected area. This formulation enables geometrically distinct objects to be examined within a unified normalization range while preserving their individual projection characteristics.

\subsection{Viewpoint Sampling and Geometric Profiling}\label{sec:npsa_profiling}
Object projection geometry depends jointly on pitch and azimuth angles. To systematically characterize its variation across viewing directions, we discretize the pitch and azimuth spaces as $\Theta=\{0^\circ,1^\circ,\ldots,90^\circ\}$ and $\Phi=\{0^\circ,45^\circ,\ldots,315^\circ\}$, respectively. This sampling scheme yields 728 pitch--azimuth combinations for each object model, covering the full pitch-angle range and multiple relative object orientations.

\textbf{Azimuth-averaged geometric profile.} The primary objective of AngleDrone is to investigate viewpoint sensitivity across different pitch-angle domains. However, the projected silhouette area at a given pitch angle may vary considerably with azimuth, particularly for objects with asymmetric or directionally structured geometries. We therefore aggregate NPSA across the sampled azimuth angles to construct a pitch-dependent geometric profile:

\begin{equation}
\overline{\operatorname{NPSA}}_c(\theta)=\frac{1}{|\Phi|}\sum_{\phi\in\Phi}\operatorname{NPSA}_c(\theta,\phi),
\label{eq:mean_npsa}
\end{equation}

where $|\Phi|=8$ denotes the number of sampled azimuth angles. This formulation assigns equal importance to each sampled azimuth, characterizing the overall geometric response to pitch-angle variations without assuming a particular distribution of object orientations in real imagery.

\textbf{Azimuthal variation range.} The averaged profile characterizes the overall geometric trend but may conceal substantial variations across azimuth angles. To retain such orientation-dependent characteristics, we define the azimuthal variation range at each pitch angle as

\begin{equation}
\mathcal{R}_c(\theta)=\left[\min_{\phi\in\Phi}\operatorname{NPSA}_c(\theta,\phi),\max_{\phi\in\Phi}\operatorname{NPSA}_c(\theta,\phi)\right].
\label{eq:npsa_range}
\end{equation}

A wider interval indicates greater sensitivity of projected silhouette area to azimuthal orientation, whereas a narrower interval indicates more consistent projected areas across the sampled orientations. Together, $\overline{\operatorname{NPSA}}_c(\theta)$ and $\mathcal{R}_c(\theta)$ characterize the overall pitch-dependent geometric trend and the associated azimuthal variability, respectively.

The proposed NPSA formulation establishes a unified geometric framework for characterizing how three-dimensional object structures respond to viewpoint variations. By separating object projection geometry from specific imaging conditions, NPSA provides an object-centric analytical perspective for understanding the category-dependent nature of viewpoint sensitivity in object detection.

\section{Benchmark Evaluation and Analysis}\label{sec:benchmarks}
\subsection{Evaluation Setup}\label{sec:eval_setup}
We evaluate horizontal bounding-box detection across the eight unified traffic-object categories. Following the COCO evaluation protocol~\cite{lin2014microsoft}, we adopt AP$_{50}$ as the primary metric, considering the predominance of small objects in AngleDrone, and report AP$_{50:95}$ as a complementary metric for assessing localization performance. All benchmark results are reported on the test set comprising 29,812 images.

Beyond conventional evaluation on the entire test set, AngleDrone establishes a viewpoint-specific evaluation protocol, in which detection metrics are computed independently across the four viewpoint domains. All domain-wise evaluations employ the same trained model and inference configuration, without viewpoint-specific adaptation or retraining. This unified protocol enables consistent assessment of detector performance across diverse viewing geometries.

\subsection{Benchmark Detectors}
We benchmark thirteen representative real-time object detectors, including nine YOLO-series models: YOLOv3-tiny~\cite{redmon2018yolov3}, YOLOv5n~\cite{jocher2020yolov5}, YOLOv6n~\cite{li2022yolov6}, YOLOv8n~\cite{jocher2023yolov8}, YOLOv9t~\cite{wang2024yolov9}, YOLOv10n~\cite{wang2024yolov10}, YOLO11n~\cite{jocher2024yolo11}, YOLO12n~\cite{tian2025yolov12}, and YOLO26n~\cite{jocher2026yolo26}. Two YOLOv8n variants, YOLOv8n-P2 and YOLOv8n-Ghost~\cite{han2020ghostnet}, are included to examine high-resolution detection and lightweight feature extraction, respectively. We additionally benchmark two Transformer-based detectors, RT-DETR-L and RT-DETR-R50~\cite{zhao2024rtdetr}. These models cover diverse architectural designs and computational capacities, enabling a systematic investigation of viewpoint robustness across real-time detectors.

\begin{table}[t]\small\centering
\caption{Overall detection accuracy and computational efficiency on the AngleDrone test set. AP is reported in \%, and GFLOPs are computed at an input resolution of $640\times640$. FPS denotes batched FP32 inference throughput on a single NVIDIA RTX 4090. The best results are highlighted in \textbf{bold}.}
\label{tab:overall}
\setlength{\tabcolsep}{4pt}
\begin{tabular}{lccccc}
\toprule
Method & AP$_{50}$ & AP$_{50:95}$ & Para.(M) & GFLOPs & FPS \\
\midrule
RT-DETR-L     & \textbf{61.47} & \textbf{37.65} & 32.00 & 103.5 & 116 \\
RT-DETR-R50   & 61.37 & 35.81 & 41.95 & 125.7 & 101 \\
YOLOv3-tiny   & 44.77 & 25.98 & 12.13 & 18.9  & \textbf{1871} \\
YOLOv5n       & 53.48 & 33.58 & 2.50  & 7.1   & 1447 \\
YOLOv6n       & 46.71 & 28.92 & 4.23  & 11.7  & 1747 \\
YOLOv8n       & 54.88 & 34.64 & 3.01  & 8.1   & 1549 \\
YOLOv8n-Ghost & 45.70 & 27.24 & \textbf{1.72} & \textbf{5.0} & 1142 \\
YOLOv8n-P2    & 56.21 & 35.93 & 2.92  & 12.2  & 1310 \\
YOLOv9t       & 54.03 & 34.08 & 1.97  & 7.6   & 664 \\
YOLOv10n      & 55.14 & 35.05 & 2.27  & 6.5   & 1198 \\
YOLO11n       & 55.29 & 34.97 & 2.58  & 6.3   & 1115 \\
YOLO12n       & 56.03 & 35.53 & 2.56  & 6.3   & 703 \\
YOLO26n       & 56.00 & 35.23 & 2.38  & 5.2   & 923 \\
\bottomrule
\end{tabular}
\end{table}
\begin{table*}[t]
\centering
\caption{Per-class detection performance on the AngleDrone test set. The best results in each column are highlighted in \textbf{bold}. (\%)}\label{tab:perclass}
\begin{tabular}{lrrrrrrrrr}
\toprule
Method & Ped. & Cyc. & Mot. & Car & Van & Tru. & Bus & Misc & mAP$_{50}$ \\
\midrule
RT-DETR-L     & 34.95 & \textbf{45.80} & \textbf{53.38} & 90.67 & \textbf{65.62} & \textbf{75.39} & \textbf{85.26} & 40.70 & \textbf{61.47} \\
RT-DETR-R50   & \textbf{36.32} & 41.89 & 52.77 & 89.92 & 63.64 & 71.19 & 82.74 & 52.46 & 61.37 \\
YOLOv3-tiny   & 18.08 & 24.82 & 34.76 & 83.19 & 44.68 & 55.02 & 70.27 & 27.35 & 44.77 \\
YOLOv5n       & 29.34 & 29.30 & 43.03 & 90.90 & 50.25 & 60.49 & 74.03 & 50.49 & 53.48 \\
YOLOv6n       & 23.19 & 20.37 & 36.16 & 89.36 & 41.99 & 50.46 & 66.59 & 45.55 & 46.71 \\
YOLOv8n       & 31.44 & 30.69 & 44.80 & 91.32 & 52.12 & 62.01 & 75.23 & 51.45 & 54.88 \\
YOLOv8n-Ghost & 22.63 & 20.85 & 36.93 & 88.31 & 40.42 & 48.04 & 63.78 & 44.59 & 45.70 \\
YOLOv8n-P2    & 34.86 & 29.76 & 45.56 & \textbf{92.61} & 51.05 & 59.11 & 73.93 & \textbf{62.75} & 56.21 \\
YOLOv9t       & 30.53 & 30.34 & 44.04 & 90.84 & 51.44 & 61.87 & 75.00 & 48.16 & 54.03 \\
YOLOv10n      & 32.53 & 31.29 & 44.45 & 91.54 & 52.36 & 62.03 & 75.05 & 51.91 & 55.14 \\
YOLO11n       & 31.78 & 31.01 & 44.93 & 91.38 & 52.65 & 63.17 & 75.87 & 51.55 & 55.29 \\
YOLO12n       & 32.13 & 32.20 & 46.02 & 91.48 & 53.00 & 64.63 & 77.21 & 51.58 & 56.03 \\
YOLO26n       & 33.13 & 30.80 & 44.81 & 91.41 & 52.63 & 62.05 & 75.27 & 57.93 & 56.00 \\
\bottomrule
\end{tabular}
\end{table*}
\subsection{Implementation Details}\label{sec:implementation}
All detectors are implemented using Ultralytics 8.4.90 and PyTorch 2.3.0 on NVIDIA RTX 4090 GPUs. Each model is initialized with pretrained weights and trained for 50 epochs at an input size of $640\times640$ pixels under a unified training configuration. Mixed-precision training and a fixed random seed are adopted, with batch sizes adjusted according to GPU memory requirements. The training pipeline incorporates Mosaic~\cite{bochkovskiy2020yolov4}, HSV perturbation, random scaling and translation, horizontal flipping, random erasing~\cite{zhong2020random}, and RandAugment~\cite{cubuk2020randaugment}. Mosaic augmentation is disabled during the final 10 epochs. Vertical flipping and arbitrary rotation are excluded to preserve the physical orientation of the observed scenes. Detailed training configurations will be provided in URL.

\subsection{Toolkit and Development Kit}\label{sec:toolkit}
AngleDrone provides an open-source evaluation toolkit and a development kit to facilitate reproducible benchmarking and future research. The evaluation toolkit extends the Ultralytics validation pipeline to support viewpoint-specific evaluation and per-image prediction recording. These records enable flexible evaluation across viewpoint domains, object categories, instance sizes, and data sources without repeated model inference.

The development kit includes:
\begin{itemize}
\item \textbf{Annotations and splits:} unified eight-class annotations in YOLO format, standardized data splits, and viewpoint-specific image lists.
\item \textbf{Image metadata:} source information, video sequences, viewpoint labels, and classification confidence.
\item \textbf{Benchmark models:} pretrained detector weights, training configurations, and training logs.
\item \textbf{Evaluation tools:} scripts for viewpoint-specific evaluation and reproduction of the experimental analyses.
\end{itemize}

The original images remain subject to their respective dataset licenses and can be obtained from the original sources. Detailed instructions for dataset preparation, model integration, and benchmark evaluation will be provided in URL.

\subsection{Benchmark Results}\label{sec:benchmark_results}
\textbf{Overall performance.}
Table~\ref{tab:overall} summarizes the detection accuracy and computational efficiency of the thirteen real-time detectors on AngleDrone. RT-DETR-L achieves the highest AP$_{50}$ and AP$_{50:95}$ of 61.47\% and 37.65\%, respectively. RT-DETR-R50 achieves a comparable AP$_{50}$ of 61.37\%, but its AP$_{50:95}$ is 1.84\% lower, indicating a more pronounced performance difference under stricter localization criteria. Among the lightweight detectors, YOLOv8n-P2, YOLO12n, and YOLO26n form the leading group, with AP$_{50}$ ranging from 56.00\% to 56.21\%. Despite using fewer than one tenth of the parameters of the RT-DETR variants, these models achieve competitive detection accuracy. Notably, YOLOv8n-P2 achieves the highest AP$_{50:95}$ among the YOLO-series detectors (35.93\%), slightly surpassing RT-DETR-R50. In contrast, YOLOv3-tiny, YOLOv6n, and YOLOv8n-Ghost exhibit relatively limited detection performance, with AP$_{50}$ ranging from 44.77\% to 46.71\%. The overall AP$_{50}$ gap of 16.70\% between the best and worst detectors highlights substantial performance disparities on AngleDrone.

The benchmark results further reveal distinct accuracy-efficiency trade-offs. The RT-DETR variants achieve superior detection accuracy at the cost of substantially higher computational complexity and lower inference throughput. The YOLO-series detectors achieve inference throughput ranging from 664 to 1,871 FPS, considerably higher than the 101-116 FPS of the RT-DETR variants. YOLOv8n-P2 offers a favorable balance between accuracy and efficiency, achieving 56.21\% AP$_{50}$ with only 2.92 million parameters and an inference throughput of 1,310 FPS. Compared with the standard YOLOv8n, the introduction of a high-resolution P2 detection head improves AP$_{50}$ and AP$_{50:95}$ by 1.33 and 1.29\%, respectively, with a moderate increase in computational cost. Conversely, YOLOv8n-Ghost achieves the lowest parameter count and computational complexity but exhibits substantially degraded detection accuracy. These results illustrate the importance of balancing feature representation capability and computational efficiency for real-time detection in challenging UAV imagery.

\begin{table*}[t]
\centering
\caption{Detection accuracy of the thirteen detectors across the four viewpoint domains on the test split. (\%)}
\label{tab:perangle}
\begin{tabular}{lcccccccc}
\toprule
\multirow{2}{*}{Method} & \multicolumn{2}{c}{$0^\circ$-$15^\circ$} & \multicolumn{2}{c}{$15^\circ$-$45^\circ$} & \multicolumn{2}{c}{$45^\circ$-$75^\circ$} & \multicolumn{2}{c}{$75^\circ$-$90^\circ$} \\
\cmidrule(lr){2-3}\cmidrule(lr){4-5}\cmidrule(lr){6-7}\cmidrule(lr){8-9}
 & AP$_{50}$ & AP$_{50:95}$ & AP$_{50}$ & AP$_{50:95}$ & AP$_{50}$ & AP$_{50:95}$ & AP$_{50}$ & AP$_{50:95}$ \\
\midrule
RT-DETR-L     & 62.49 & 34.86 & 65.46 & 43.97 & 40.58 & 22.90 & 51.73 & 32.13 \\
RT-DETR-R50   & 61.54 & 32.00 & 66.84 & 43.31 & 36.82 & 19.64 & 47.88 & 28.76 \\
YOLOv3-tiny   & 38.87 & 19.71 & 49.87 & 31.70 & 24.07 & 13.57 & 37.02 & 22.44 \\
YOLOv5n       & 46.82 & 26.20 & 60.00 & 41.06 & 29.73 & 17.92 & 41.62 & 26.79 \\
YOLOv6n       & 38.75 & 21.30 & 54.59 & 37.13 & 25.28 & 15.23 & 35.25 & 22.37 \\
YOLOv8n       & 48.46 & 27.34 & 61.33 & 42.18 & 30.60 & 18.59 & 42.91 & 27.64 \\
YOLOv8n-Ghost & 36.89 & 19.51 & 53.92 & 35.15 & 24.35 & 14.07 & 34.73 & 21.38 \\
YOLOv8n-P2    & 49.98 & 28.76 & 63.37 & 44.33 & 31.13 & 19.10 & 42.03 & 27.06 \\
YOLOv9t       & 46.95 & 26.49 & 60.32 & 41.40 & 30.88 & 18.62 & 42.83 & 27.64 \\
YOLOv10n      & 48.55 & 27.76 & 61.49 & 42.51 & 31.27 & 19.12 & 43.41 & 28.12 \\
YOLO11n       & 48.38 & 27.61 & 61.42 & 42.29 & 31.54 & 19.16 & 43.82 & 28.33 \\
YOLO12n       & 50.11 & 28.54 & 61.67 & 42.54 & 31.96 & 19.50 & 44.67 & 29.07 \\
YOLO26n       & 50.02 & 28.01 & 61.78 & 42.28 & 32.12 & 19.41 & 43.75 & 28.13 \\
\bottomrule
\end{tabular}
\end{table*}
\textbf{Per-class performance.}
Table~\ref{tab:perclass} presents the category-wise detection performance of the thirteen detectors. Substantial disparities are observed across object categories. The \texttt{car} category consistently achieves high detection accuracy, with AP$_{50}$ exceeding 88\% for twelve detectors and reaching 92.61\% for YOLOv8n-P2. The \texttt{bus} category also achieves relatively high detection accuracy, despite its limited number of annotated instances. In contrast, \texttt{pedestrian} and \texttt{cyclist} remain particularly challenging, with the highest AP$_{50}$ of only 36.32\% and 45.80\%, respectively. These observations indicate that category frequency alone cannot fully account for the disparities in detection performance. Category-specific characteristics, including instance size and visual appearance, may also contribute to differences in detection difficulty. Improving detection performance on these challenging categories therefore remains an important direction for future research.

The performance disparities among detectors also vary considerably across categories. The AP$_{50}$ gap between the best and worst detectors is only 9.42\% for \texttt{car}, compared with 25.43\%, 25.20\%, and 27.35\% for \texttt{cyclist}, \texttt{van}, and \texttt{truck}, respectively. The RT-DETR variants exhibit particularly strong performance on these challenging categories. Specifically, RT-DETR-L surpasses the best YOLO-series detector by 13.60\%, 12.62\%, and 10.76\% on \texttt{cyclist}, \texttt{van}, and \texttt{truck}, respectively. However, its advantage is less pronounced on certain categories. YOLOv8n-P2 achieves the highest AP$_{50}$ on \texttt{car} and \texttt{misc}, at 92.61\% and 62.75\%, respectively, and achieves competitive performance on \texttt{pedestrian}. Compared with YOLOv8n, the P2 variant improves AP$_{50}$ on \texttt{pedestrian} and \texttt{misc} by 3.42\% and 11.30\%, respectively, suggesting the potential benefits of incorporating high-resolution features for detecting small objects.

The conventional evaluation establishes an overall performance baseline and reveals substantial differences across detector architectures and object categories. However, these aggregate results do not explicitly characterize detector behavior under different viewing geometries. The following analysis investigates viewpoint-specific detection performance to reveal patterns that are concealed by overall evaluation.

\subsection{Viewpoint-Specific Detection Performance}\label{sec:viewpoint_results}
We evaluate each detector across the four viewpoint domains under identical inference settings to systematically characterize its viewpoint sensitivity.

\begin{figure}[t]
\centering
\includegraphics[width=\columnwidth]{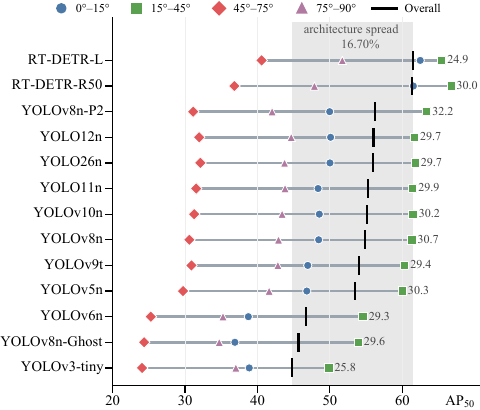}
\caption{Viewpoint-specific detection performance of thirteen detectors on the AngleDrone test set. Colored markers represent AP$_{50}$ in the four viewpoint domains, and black ticks indicate overall AP$_{50}$. Horizontal lines span the best and worst domain-wise results, with the corresponding performance gaps indicated on the right.}
\label{fig:domain_dumbbell}
\end{figure}

\textbf{Overall viewpoint sensitivity.}
Table~\ref{tab:perangle} and Fig.~\ref{fig:domain_dumbbell} reveal a striking observation: performance variations across viewpoint domains substantially exceed the overall performance differences across detector architectures. For each detector, the AP$_{50}$ gap between its best and worst domains ranges from 24.9\% to 32.2\%, whereas the overall AP$_{50}$ of the thirteen detectors spans only 16.70\%. The intra-detector variation across viewpoints is therefore approximately 1.5-1.9 times the inter-detector variation in overall performance. Even RT-DETR-L, which achieves the highest overall accuracy and exhibits the smallest domain gap, shows a variation of 24.9\%. Similar disparities are observed for AP$_{50:95}$, with domain gaps ranging from 18.13\% to 25.23\%. These results demonstrate that substantial viewpoint sensitivity persists across different detector architectures and evaluation criteria.

A consistent pattern emerges across all thirteen detectors: both shallow-view domains ($0^\circ$-$45^\circ$) achieve higher accuracy than either of the steep-view domains ($45^\circ$-$90^\circ$). The lowest AP$_{50}$ among the two shallow-view domains exceeds the highest among the two steep-view domains by 1.85\%-13.66\% across detectors. Consistent observations are obtained on the validation set, where the domain-wise performance gaps range from 22.50\% to 30.06\%, considerably exceeding the overall performance spread of 16.93\%. These findings highlight systematic performance disparities across viewpoint domains, reflecting the diverse viewing geometries and associated imaging conditions encountered in AngleDrone.

\textbf{Viewpoint-dependent performance disparities.}The performance disparities among detectors vary considerably across viewpoint domains. The AP$_{50}$ spread reaches 25.60\% in the grazing domain, compared with 16.97\%, 16.51\%, and 17.00\% in the remaining three domains. This observation suggests that near-horizontal views present greater challenges for certain detectors, leading to more pronounced performance differences across architectures.

The relative advantages of lightweight detectors also vary across viewpoints. YOLOv8n-P2 achieves the highest AP$_{50}$ among lightweight detectors in the low-oblique domain, whereas YOLO26n performs best in the high-oblique domain. More notably, despite achieving the highest overall AP$_{50}$ among lightweight detectors, YOLOv8n-P2 exhibits the largest domain-wise performance gap (32.2\%) among all thirteen models. These observations demonstrate that superior overall accuracy does not necessarily translate into consistent performance across viewing geometries.

\begin{figure}[t]
\centering
\includegraphics[width=\columnwidth]{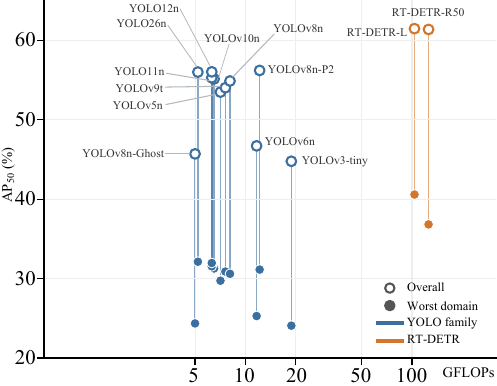}
\caption{Overall and worst-domain detection performance versus computational complexity on the AngleDrone test set. Computational complexity is measured in GFLOPs at an input resolution of $640\times640$ and displayed on a logarithmic scale.}
\label{fig:accuracy_cost}
\end{figure}

\textbf{Accuracy-robustness-efficiency trade-offs.}
The substantial performance variations across viewpoint domains have important implications for detector selection in UAV applications. Fig.~\ref{fig:accuracy_cost} compares overall and worst-domain AP$_{50}$ against computational complexity. Across the thirteen detectors, the performance drop from overall to worst-domain AP$_{50}$ ranges from 20.70\% to 25.08\%, revealing considerable discrepancies between overall accuracy and performance under challenging viewpoints.

Among lightweight detectors, YOLO26n achieves the highest worst-domain AP$_{50}$ of 32.12\% with only 5.2 GFLOPs, outperforming several detectors with higher computational complexity. YOLOv8n-P2 achieves the highest overall AP$_{50}$ among lightweight detectors but delivers lower worst-domain accuracy than YOLO26n, despite requiring more than twice the computational complexity. The two RT-DETR variants achieve higher overall and worst-domain accuracy than the YOLO-series detectors, but still exhibit substantial performance degradation in their worst domains. Notably, the performance drop from overall to worst-domain AP$_{50}$ remains considerable across detectors with widely varying computational complexity. These observations suggest that neither higher computational complexity nor superior overall accuracy necessarily ensures greater viewpoint robustness. Detector selection for UAV applications should therefore jointly consider overall accuracy, worst-domain performance, and computational efficiency.

Overall, viewpoint-specific evaluation reveals substantial performance disparities that remain concealed under conventional overall evaluation. Given the dynamic viewing geometries anticipated in future UAV applications, both overall accuracy and performance robustness across viewpoints should be considered when assessing object detectors.

\begin{figure*}[t]
\centering
\includegraphics[width=\linewidth]{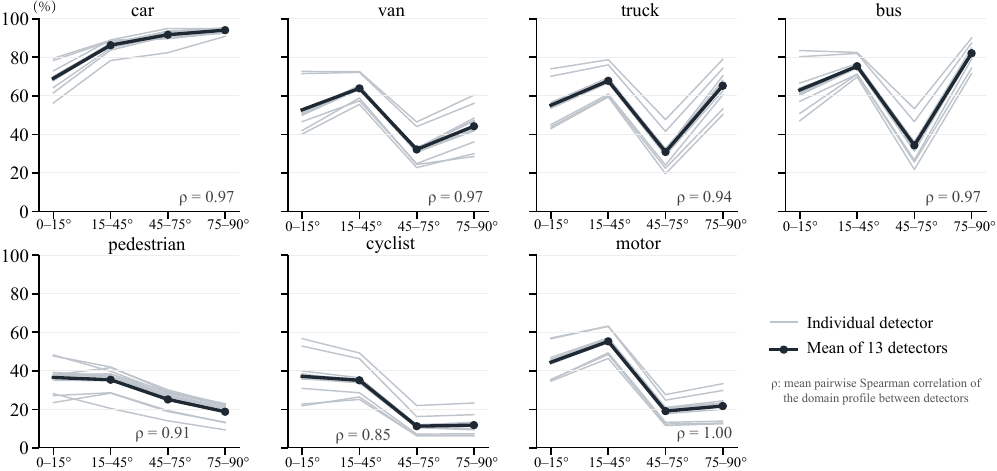}
\caption{Category-wise detection performance across the four viewpoint domains on the AngleDrone test set. Gray curves represent individual detectors, and the black curve denotes their mean AP$_{50}$. For each category, $\rho$ denotes the mean pairwise Spearman correlation between the viewpoint-specific performance profiles of the thirteen detectors.}
\label{fig:class_trends}
\end{figure*}
\subsection{Category-Dependent Viewpoint Sensitivity}\label{sec:domain_patterns}
The substantial performance disparities across viewpoint domains raise a further question: do different object categories exhibit similar responses to viewpoint variations? We investigate this question through category-wise detection performance, instance size statistics, and detection failure characteristics. Unless otherwise specified, category-wise AP$_{50}$ values are averaged over the thirteen benchmark detectors.

\textbf{Category contributions to domain-wise performance gaps.} The mean AP$_{50}$ across the thirteen detectors is 17.61\% higher in the shallow-view domains than in the steep-view domains on the test set, with a comparable difference of 16.29\% on the validation set. Decomposing this gap into category-wise contributions reveals substantial differences among object categories. The largest contributions originate from \texttt{misc}, \texttt{motor}, and \texttt{cyclist}, accounting for 30.9\%, 20.9\%, and 17.4\% of the overall gap, respectively. The remaining contributions come from \texttt{van} (14.3\%), \texttt{pedestrian} (9.9\%), \texttt{truck} (9.5\%), and \texttt{bus} (7.8\%). Interestingly, \texttt{car} exhibits a negative contribution of $-10.8\%$, partially offsetting the overall performance gap. This observation indicates that the direction and magnitude of viewpoint sensitivity differ considerably across object categories.

The contribution of \texttt{misc} is partly associated with its uneven annotation coverage across data sources. Nevertheless, excluding this category still yields domain-wise performance gaps of 22.78-25.84\% across the thirteen detectors. The substantial performance variations across viewpoints therefore persist beyond the influence of this particular category.

\textbf{Category-specific performance patterns.}
Fig.~\ref{fig:class_trends} presents the domain-wise AP$_{50}$ profiles of seven major traffic-object categories. Three representative patterns emerge as the pitch angle increases: progressively increasing performance, non-monotonic performance, and overall decreasing performance.

\emph{Increasing pattern.} The \texttt{car} category exhibits a consistent improvement in detection accuracy as the pitch angle increases. Its mean AP$_{50}$ rises from 69.0\% in the grazing domain to 94.1\% in the near-nadir domain. For all thirteen detectors, the performance in both steep-view domains exceeds that in either shallow-view domain. The corresponding differences between steep and shallow views reach 15.24\% and 15.55\% on the test and validation sets, respectively.

\emph{Non-monotonic pattern.} The \texttt{van}, \texttt{truck}, and \texttt{bus} categories exhibit more complex performance variations. Their detection accuracy improves in the low-oblique domain, drops substantially in the high-oblique domain, and subsequently recovers toward near-nadir views. For example, the mean AP$_{50}$ of \texttt{bus} decreases to 34.3\% in the high-oblique domain before recovering to 82.1\% in the near-nadir domain.

\emph{Overall decreasing pattern.} Pedestrians and two-wheelers exhibit an opposite response to viewpoint variations. The mean AP$_{50}$ of \texttt{pedestrian}, \texttt{cyclist}, and \texttt{motor} decreases from approximately 40\% in the shallow-view domains to below 19\% in the steep-view domains. Although \texttt{motor} exhibits an initial improvement in the low-oblique domain, all three categories experience substantial performance degradation toward steeper viewpoints. For each of these categories, both shallow-view domains consistently outperform both steep-view domains across all thirteen detectors.

The non-monotonic patterns observed for large vehicles should be interpreted in the context of the multi-source composition of AngleDrone. The high-oblique domain consists of UAVDT and VisDrone imagery, with UAVDT contributing 78.1\% of its instances. Moreover, \texttt{bus} and \texttt{truck} account for only 0.4\% and 1.1\% of the instances in this domain, respectively. Differences in scene complexity, imaging conditions, and category representation across the constituent datasets may contribute to the pronounced performance degradation in this domain. The observed non-monotonic patterns should therefore not be attributed exclusively to variations in pitch angle.

\textbf{Statistical interpretation through instance size.}
Instance size provides another important perspective for interpreting the three performance patterns. The category-specific scale statistics in Table~\ref{tab:class_scale} reveal substantial variations in apparent object size across viewpoint domains. For \texttt{van}, \texttt{truck}, and \texttt{bus}, instance sizes decrease in the high-oblique domain and subsequently increase in the near-nadir domain, broadly following their non-monotonic detection performance profiles. In particular, the median effective side lengths of \texttt{truck} and \texttt{bus} increase from 17.4 and 17.8 pixels in the high-oblique domain to 45.3 and 55.9 pixels in the near-nadir domain, respectively. A similar correspondence is observed for \texttt{motor}. For \texttt{pedestrian}, the median effective side length decreases monotonically from 15.1 to 8.8, 7.1, and 6.3 pixels across the four domains, accompanied by a consistent decline in mean AP$_{50}$ from 36.5\% to 35.4\%, 25.1\%, and 18.8\%. These observations reveal a clear statistical association between instance size and detection performance for several object categories.

Such correspondence, however, is not consistent across all categories. The median effective side lengths of \texttt{car} in the grazing and high-oblique domains are nearly identical (14.7 and 14.5 pixels), yet its mean AP$_{50}$ differs by 22.7 percentage points. Similarly, the median effective side length of \texttt{cyclist} remains relatively stable across the four domains, ranging from 11.0 to 13.2 pixels, whereas its mean AP$_{50}$ decreases substantially from 37.1\% in the grazing domain to 11.8\% in the near-nadir domain. The \texttt{motor} category also exhibits comparable instance sizes in the grazing and near-nadir domains despite considerably different detection performance. Instance size thus provides an important statistical basis for interpreting category-dependent performance variations, but cannot fully account for the diverse responses of object categories to viewpoint changes.

More importantly, the three category-specific performance patterns are highly consistent across detector architectures. As shown in Fig.~\ref{fig:class_trends}, the mean pairwise Spearman correlations between detector-specific performance profiles range from 0.85 to 1.00 across the seven categories. Such consistency indicates that, despite substantial differences in absolute detection accuracy, diverse detector architectures exhibit similar category-specific responses to viewpoint variations. These systematic patterns motivate a further investigation into the geometric characteristics of objects under different viewing directions.

\begin{figure*}[t]
\centering
\includegraphics[width=\linewidth]{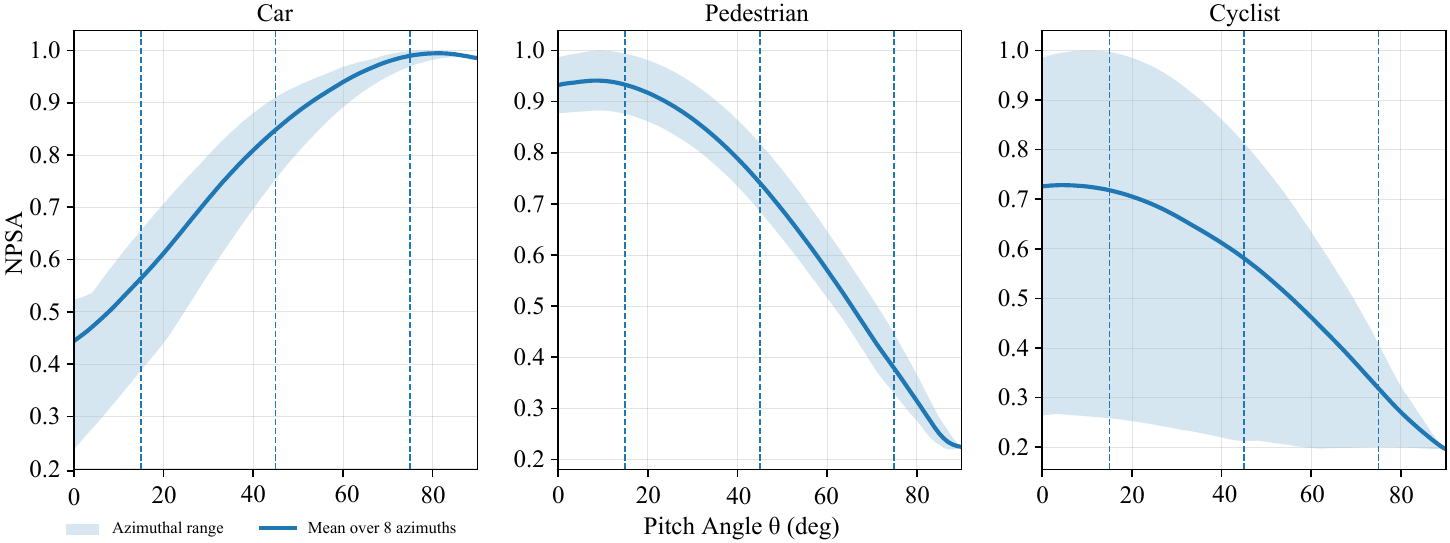}
\caption{NPSA profiles of representative car, pedestrian, and cyclist models across the full pitch-angle range. Solid curves represent the azimuth-averaged NPSA profiles $\overline{\operatorname{NPSA}}_c(\theta)$, while shaded regions indicate the corresponding azimuthal variation ranges $\mathcal{R}_c(\theta)$. Dashed vertical lines delineate the four viewpoint domains.}
\label{fig:npsa}
\end{figure*}
\subsection{NPSA-Based Geometric Interpretation}\label{sec:npsa_analysis}
The category-dependent detection patterns revealed in Section~\ref{sec:domain_patterns} motivate a geometric investigation into how different object structures respond to viewpoint variations. Using the NPSA formulation introduced in Section~\ref{sec:geometric_characterization}, we characterize the projected silhouette variations of three representative object categories under controlled projection conditions and examine their correspondence with the observed detection performance patterns.

\textbf{Category-specific projection geometry.} Fig.~\ref{fig:npsa} presents the NPSA profiles of the three representative object models across the full pitch-angle range. Despite being evaluated under identical projection settings, these objects exhibit substantially different geometric responses to viewpoint variations.

The \texttt{car} model exhibits an overall increasing NPSA profile, with its azimuth-averaged value increasing from 0.44 under horizontal observation to nearly 1.0 toward nadir. This variation reflects the horizontally extended structure of vehicles, which presents an increasingly prominent projected footprint as the viewing angle becomes steeper. The variation across azimuth angles also gradually diminishes toward nadir, indicating reduced sensitivity of the projected silhouette area to vehicle orientation.

The \texttt{pedestrian} model exhibits a contrasting geometric response. Its mean NPSA remains relatively high under shallow viewing angles but decreases progressively toward nadir, reaching 0.22 at $90^\circ$. This reduction is associated with the vertically elongated structure of the human body. As the viewing angle increases, the vertical extent contributes progressively less to the projected silhouette, resulting in a substantially reduced projected area under near-nadir observations.

The \texttt{cyclist} model also exhibits an overall decreasing NPSA profile, accompanied by considerable variations across azimuth angles under shallow and intermediate views. These variations reflect the directional structure of the bicycle and rider, whose projected silhouettes differ substantially between lateral and frontal observations. Toward nadir, both the mean NPSA and its azimuthal variation decrease considerably, with the mean value reaching 0.20.

These contrasting geometric profiles indicate that viewpoint variations affect object projection in a strongly structure-dependent manner. Horizontally extended objects tend to retain or increase their projected silhouette areas under steep observations, whereas vertically elongated objects may exhibit substantial reductions. The azimuthal variation further reveals that objects observed at identical pitch angles can present considerably different projected geometries depending on their orientations.

\textbf{Geometric interpretation of detection patterns.}
The category-specific NPSA profiles show broadly similar trends to the detection performance patterns observed in Fig.~\ref{fig:class_trends}, providing a geometric perspective complementary to the statistical analysis in Section~\ref{sec:domain_patterns}.

\emph{Car.} The increasing NPSA profile is consistent with the progressive improvement in car detection toward steeper viewpoints. Although the median instance size of \texttt{car} varies non-monotonically across the four viewpoint domains, its detection accuracy increases consistently. The projected geometry provides an additional perspective on this observation: steep viewing angles reveal a larger proportion of the horizontally extended vehicle footprint, whereas shallow views present a relatively smaller projected silhouette. The correspondence between increasing NPSA and detection accuracy suggests that the geometric characteristics of vehicle projection are relevant to its distinctive viewpoint-dependent detection behavior.

\emph{Pedestrian.} The detection performance, instance size, and NPSA of pedestrians exhibit broadly consistent decreasing trends toward steeper viewpoints. The NPSA profile reveals how the vertically elongated human body contributes progressively less to the projected silhouette as the pitch angle increases. Consequently, near-nadir observations present substantially different geometric structures from the familiar standing silhouette observed under shallow views. The statistical and geometric observations jointly suggest that pedestrian detection under steep viewpoints is challenged by both limited spatial extent in real imagery and substantial changes in projected body geometry.

\begin{figure*}[t]
\centering
\includegraphics[width=\linewidth]{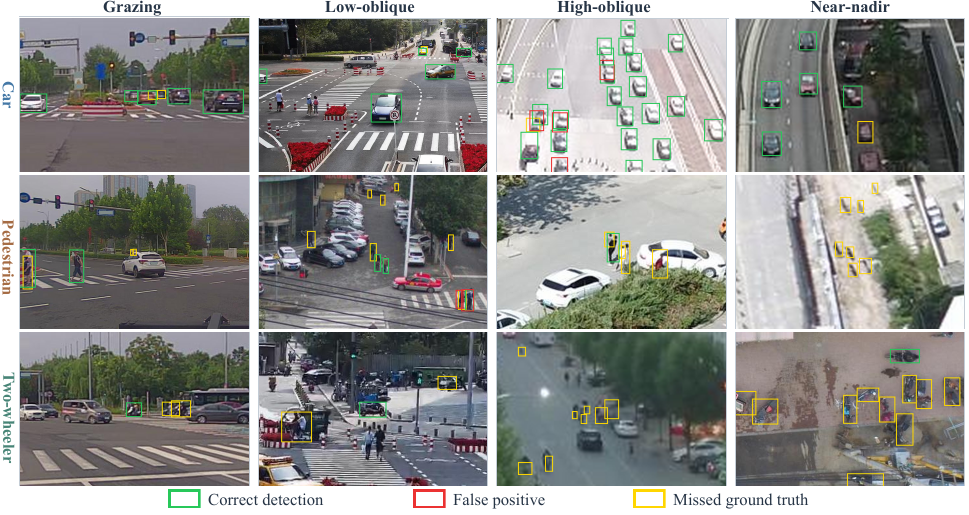}
\caption{Representative detection results of YOLOv8n-P2 across the four viewpoint domains. For each category and viewpoint domain, we select examples whose recall is closest to the mean recall.}
\label{fig:real_detections}
\end{figure*}
\emph{Cyclist.} The \texttt{cyclist} category provides a particularly informative example of the distinction between apparent instance size and projected silhouette geometry. Its median instance size remains relatively stable across viewpoint domains, whereas both its detection accuracy and NPSA exhibit substantial overall degradation toward steeper viewpoints. Objects enclosed by bounding boxes of comparable sizes do not necessarily present comparable projected structures. Shallow observations may reveal distinctive wheel, frame, and rider configurations, whereas steep observations considerably alter these structures and reduce the projected silhouette area. The decreasing NPSA provides a geometric characterization of this transformation, offering insights that are not directly captured by bounding-box size statistics.

The statistical and geometric analyses characterize viewpoint sensitivity from two complementary perspectives. Instance size describes the apparent spatial extent of objects in real imagery, incorporating the combined effects of object dimensions and imaging conditions. NPSA instead characterizes the relative variation in projected silhouette area associated with object geometry under controlled projection conditions. The observed correspondence between NPSA profiles and category-specific detection patterns suggests that object projection geometry constitutes an important aspect of viewpoint-dependent recognition, beyond the consideration of apparent object size alone.

\subsection{Discussion}\label{sec:discussion}
\textbf{Viewpoint-dependent detection failures.} The category-dependent performance variations are further reflected in distinct detection failure patterns. Taking YOLOv8n-P2 as an example, the false-positive proportion for \texttt{car} decreases from 28.0\% in the grazing domain to 9.3\% in the near-nadir domain. In contrast, the recall of \texttt{pedestrian} decreases from 34.3\% in the low-oblique domain to 13.5\% in the near-nadir domain, accompanied by an increase in localization failures at IoU 0.75 from 54.2\% to 64.1\%. The recall of \texttt{cyclist} similarly decreases from 26.8\% under shallow views to 4.1\% under steep views.

Fig.~\ref{fig:real_detections} visually illustrates these failure patterns. Cars under grazing views frequently exhibit mutual occlusion and incomplete outlines, whereas pedestrians and two-wheelers become less recognizable under steep views due to changes in their distinctive structural configurations. These observations are consistent with the geometric characteristics revealed by NPSA, although real-world detection failures also involve occlusion, background interference, and image resolution. More importantly, viewpoint variations affect not only the overall detection accuracy but also the relative prevalence of missed detections, false positives, and localization errors in a category-dependent manner. Viewpoint robustness therefore involves maintaining both object recognition and spatial localization capabilities under changing viewing geometries.

\textbf{Implications for viewpoint-robust detection.} The substantial discrepancies between overall and worst-domain accuracy demonstrate the importance of complementing overall evaluation with viewpoint-specific assessment. The contrasting responses of different object categories further suggest that viewpoint robustness should not be treated as a uniform recognition problem. Viewpoint variations alter not only apparent object size but also projected structures, contours, and spatial configurations. Category-aware and geometry-aware feature learning may therefore provide promising directions for accommodating heterogeneous appearance variations beyond conventional scale-aware detection.

\textbf{Influence of heterogeneous data sources.} The integration of multiple data sources enables AngleDrone to cover the full pitch-angle range, but also introduces differences in scene characteristics, imaging conditions, and annotation coverage across viewpoint domains. For example, some datasets focus exclusively on vehicle annotations, meaning that correctly detected pedestrians may be counted as false positives if they are not annotated. However, restricting category-wise evaluation to sources with corresponding category annotations yields nearly unchanged mean detection performance, suggesting that annotation differences alone cannot explain the observed category-dependent patterns.

Future UAV datasets could benefit from systematic image acquisition across the full pitch-angle range, with consistent imaging configurations, repeated observations of the same scenes and objects, and unified annotation standards. Such datasets would enable more controlled investigations of viewpoint sensitivity and provide stronger support for developing viewpoint-robust detectors.

\textbf{Limitations and future directions.} The current NPSA analysis considers only representative three-dimensional object models and their projected silhouette areas. Objects within the same category may exhibit different geometric responses due to variations in shape and structure. Moreover, orthographic projection may not fully reflect the perspective effects present in close-range UAV imagery. Future work could extend the geometric analysis to more diverse object models, different projection settings, and additional geometric properties, such as silhouette contours and visible object components, to provide a more comprehensive understanding of viewpoint sensitivity.

\section{Conclusion}\label{sec:conclusion}
We introduced \textbf{AngleDrone}, a viewpoint-resolved benchmark for UAV optical object detection, comprising 99,271 images and approximately 2.2 million annotated instances across eight traffic categories and four viewpoint domains. AngleDrone integrates full-range viewpoint coverage, explicit viewpoint annotations, and a standardized evaluation protocol, together with publicly available benchmark resources and evaluation tools.

Experiments with thirteen real-time detectors reveal that performance differences across viewpoint domains substantially exceed the overall performance disparities among detector architectures. More importantly, viewpoint sensitivity exhibits systematic category-dependent patterns across diverse detectors. The proposed NPSA further provides an object-centric geometric measure for interpreting these patterns, revealing complementary insights into viewpoint-induced silhouette variations beyond apparent object size alone. These findings establish viewpoint as an essential dimension in the evaluation and development of UAV object detectors.

Future work will focus on controlled multi-view data acquisition, continuous viewpoint annotation, and geometry-aware detection approaches. We envision AngleDrone as a unified research platform that advances UAV object detection from aggregate accuracy optimization toward reliable recognition across diverse viewing geometries.

\bibliographystyle{IEEEtran}
\bibliography{references}

\end{document}